\documentclass[10pt,twocolumn,letterpaper]{article}

\usepackage[final]{cvpr}      
\usepackage{indentfirst}
\usepackage{amsmath,amssymb,mathtools,algorithm,algpseudocode}

\usepackage{tocloft}
\usepackage{amsfonts,mathtools,amsthm}
\usepackage{algorithm,algpseudocode}
\usepackage{graphicx,array,booktabs,multirow,tabularx,makecell}
\usepackage{microtype,textcomp,url}
\usepackage{indentfirst}
\definecolor{cvprblue}{rgb}{0.21,0.49,0.74}
\definecolor{tong}{RGB}{248,248,230}
\definecolor{p}{RGB}{242,238,250}
\definecolor{blue}{RGB}{0,90,200}
\definecolor{pinkbold}{RGB}{204, 0, 0}

\makeatletter
\@ifundefined{theorem}{\newtheorem{theorem}{Theorem}}{}
\@ifundefined{corollary}{}{}
\@ifundefined{definition}{}{}
\@ifundefined{assumption}{}{}
\providecommand{\@LN}[2]{}
\makeatother

\usepackage[table]{xcolor}
\usepackage{multirow}
\usepackage{graphicx}
\usepackage{booktabs}
\usepackage{enumitem}
\usepackage{caption} 

\usepackage{amsmath}   
\usepackage{amssymb}   
\usepackage{amsfonts}  
\definecolor{tong}{RGB}{248,248,230}
\definecolor{p}{RGB}{242,238,250}
\definecolor{q}{RGB}{230, 247, 251}
\definecolor{blue}{RGB}{0,90,200}
\usepackage{makecell}
\definecolor{pinkbold}{RGB}{204, 0, 0}

\usepackage{amsthm}    
\theoremstyle{plain}

\newcommand{\sg}{\operatorname{sg}}
\newcommand{\Up}{\operatorname{Up}}
\newcommand{\Avg}{\operatorname{Avg}}

\theoremstyle{remark}

\usepackage{tabularx}
\usepackage{makecell}
\usepackage{adjustbox}

\definecolor{citeOchre1}{RGB}{220,20,60}
\definecolor{citeOchre}{RGB}{217,0,100} 
\definecolor{uclcolor}{RGB}{217,0,124} 
\definecolor{cvprblue}{rgb}{0.21,0.49,0.74}

\usepackage[pagebackref]{hyperref} 
\hypersetup{
    colorlinks=true,
    linkcolor=cvprblue,    
    citecolor=citeOchre,        
    urlcolor=cvprblue             
}

\title{MemoryPSI: Rethinking Capacity in Lightweight 3D Medical Image Segmentation}

\author{
Xinyu Tong$^{1}$\thanks{\textit{Equal contribution.\ \ \ \ $^\dagger$\textit{Corresponding authors.}}}\quad
Meihua Zhou$^{1*}$$^\dagger$ \quad
Haitao Li$^2$  \quad
Zaiyan Zhang$^3$  \quad
Tianlong Zheng$^1$ \\
Xingyue Zhao$^4$  \quad
Wenke Huang$^5$  \quad
Li Yang$^6$$^\dagger$
\\[0.5em]
\small
$^1$ \textit{UCAS} \quad
$^2$ \textit{Zhejiang University} \quad
$^3$ \textit{Wuhan University} \quad
$^4$ \textit{Peking Union Medical College}\\
\small
$^5$ \textit{Nanyang Technological University} \quad
$^6$ \textit{Wannan Medical University}
}

\makeatletter
\g@addto@macro\@maketitle{
\noindent\begin{minipage}{\textwidth}
\centering
\captionsetup{type=figure,hypcap=false}
\includegraphics[width=\linewidth]{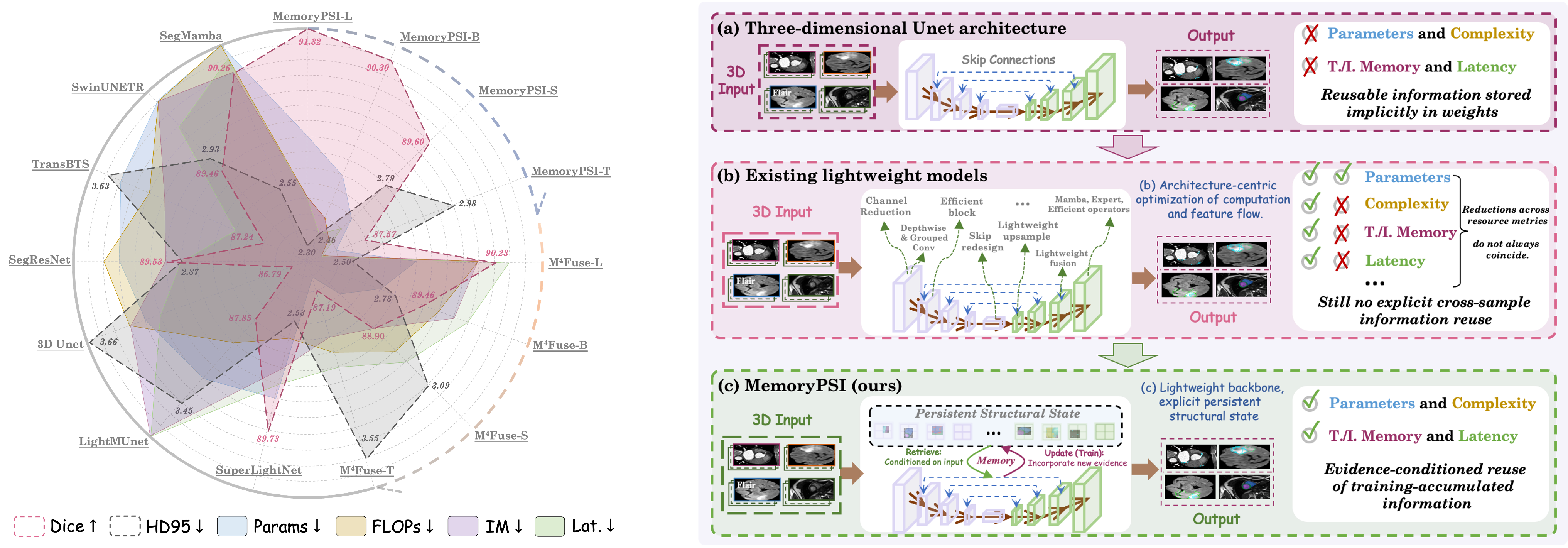}
\caption{\textbf{Left:} Accuracy and resource efficiency of representative 3D segmentation models (details in Tables~\ref{tab:brats}
and~\ref{tab:efficiency}), highlighting the need to
balance accuracy, computation, memory, and latency
rather than merely reduce parameter count.
\textbf{Right:} Three design paradigms:
(a) conventional 3D U-Nets implicitly encode reusable
structural knowledge in network parameters.
(b) architecture-centric lightweight models improve
efficiency through compact feature extraction,
propagation, and fusion, typically retaining
cross-patient knowledge implicitly in learned weights.
(c) MemoryPSI rethinks capacity by decoupling parametric
computation from reusable knowledge stored in a
fixed-size persistent state. Reliability-aware,
non-gradient consolidation maintains this state during
training, enabling evidence-conditioned retrieval and
structure-guided bounded correction with the state
frozen at inference. \textbf{\textit{(Best viewed with zoom.)}}}
\label{fig:motivation}
\end{minipage}\par\vspace{6pt}
}
\makeatother

\begin{document}
\maketitle

\begin{abstract}
Lightweight 3D medical image segmentation has largely advanced through architectural compression.
We explore a complementary dimension of capacity: where reusable structural knowledge is maintained and how it is utilized. We propose MemoryPSI, a Memory-guided Prior-State Integration framework that rethinks capacity through parameter--knowledge decoupling. A compact network extracts patient-specific evidence, while a fixed-size persistent structural state accumulates reusable representations through reliability-aware, non-gradient consolidation during training and remains frozen at inference. Evidence-conditioned retrieval constructs patient-adaptive structural priors, and structure-guided bounded correction regulates their influence on current semantic features. Across four 3D medical segmentation benchmarks, MemoryPSI achieves state-of-the-art accuracy among lightweight models with substantial savings in computation, GPU memory, and inference latency. On BraTS2023, MemoryPSI reaches 91.32\% average Dice with only 2.54M parameters and approximately 1/60 of the FLOPs of SegMamba. Smaller MemoryPSI models also outperform wider evidence-only backbones at lower computational cost. Controlled three-arm comparisons across four model scales further reveal that fixed-state interaction yields non-monotonic gains, whereas the incremental benefit of training-time consolidation increases with model capacity. These findings challenge the view that persistent information merely compensates for limited parametric capacity, establishing information allocation as a complementary design dimension alongside architectural compression. The code will be made publicly available.
\end{abstract}

\section{Introduction}
\label{sec:introduction}
Three-dimensional (3D) medical image segmentation underpins computer-aided diagnosis, treatment planning, and quantitative image analysis~\citep{li2025dc,tong2026cloe}.
Accurate segmentation requires anatomical context and patient-specific detail.
Convolutional networks~\citep{brox20163d,milletari2016vnet,isensee2021nnu,myronenko20183d,roy2023mednext}, Transformers~\citep{wang2021transbts,hatamizadeh2022unetr,hatamizadeh2021swin,he2023swinunetr}, and state-space models~\citep{gu2023mamba,ma2024umamba,xing2024segmamba} have advanced volumetric segmentation, alongside the adaptation of self-supervised representations from DINO and its successors~\citep{caron2021dino,oquab2023dinov2,simeoni2025dinov3,hu2026dino}.
High-resolution volumes nevertheless impose substantial computational and memory demands.
Parameter count alone does not capture floating-point operations (FLOPs), GPU memory use, or inference latency (Fig.~\ref{fig:motivation}, left).
Achieving \emph{accurate segmentation under limited processing capacity and deployment resources} therefore remains a central design challenge.

Lightweight architectures address this challenge through efficient operators, compact encoder--decoders, and selective fusion~\citep{liao2024lightm,yu2025superlightnet,Tyagi2026LightMedSeg,zhou2026m}.
These approaches reduce the cost of processing each scan. Cross-image contrast exploits relations across training images~\citep{wang2021pixelcontrast}, while prototype segmentation and medical memory priors can reuse explicit training-derived representations~\citep{zhou2022prototype,Tang2025SimMPNet}.
In compact 3D models that retain such representations at inference, selecting and integrating relevant information incurs additional computational costs. The resulting question is \emph{whether maintained cohort features can improve patient-specific segmentation beyond the capacity added by their retrieval pathway.}\par

We introduce \textit{Memory-guided Prior-State Integration (MemoryPSI)}.
Its \emph{parameter--knowledge decoupling} separates gradient-based parameter learning from persistent state maintenance. A compact evidence stream processes the current volume, and a fixed-size state retains pooled training features.
Evidence-Conditioned Retrieval selects stored information using current features, and structure-guided Bounded Correction limits its local contribution.
Reliability-Aware State Consolidation updates the state during training according to predictive uncertainty and prior--evidence disagreement.
Freezing the state at evaluation makes predictions independent of patient order.

Matched comparisons on BraTS2023 separate fixed-state interaction from consolidation.
No Consolidation (NoConso) retains the retrieval and correction architecture with a fixed randomly initialized state, while Full (MemoryPSI) enables state updates. Consolidation gains increase across T/S/B/L, while fixed-state interaction gains vary nonmonotonically. Separate encoder--latent width studies support \emph{effective state use as a capacity-dependent property} within the evaluated model family.

Our main contributions are as follows:
\begin{itemize}
    \item We investigate information allocation in lightweight 3D medical image segmentation through a compact, class-agnostic persistent structural state, and characterize how training-time consolidation benefits vary with capacity.
    \item We propose MemoryPSI as a coordinated
    retrieve--correct--consolidate mechanism:
    evidence-conditioned retrieval selects relevant stored information, structure-guided bounded correction controls its influence, and reliability-aware non-gradient updates maintain the persistent state. Conditional analysis characterizes correction via an evidence-anchored quadratic objective
    and derives bounds on state updates.

    \item MemoryPSI achieves state-of-the-art accuracy among lightweight models across four 3D benchmarks, with low cost, GPU memory use, and inference latency.

    \item Three-arm studies across four model scales reveal non-monotonic gains from fixed-state interaction, whereas the additional benefit of consolidation increases with capacity. Smaller variants also outperform wider evidence-only backbones at lower computational cost.
\end{itemize}

\section{Related Work}
\label{sec:related}

\noindent\textbf{Lightweight 3D medical segmentation.}
Lightweight 3D segmentation reduces computational and memory costs through efficient operators and compact architectures.
Depthwise separable convolutions, popularized by MobileNets~\cite{howard2017mobilenets}, enable efficient feature processing, while 3D UX-Net~\cite{lee20233duxnet} employs large-kernel depthwise convolutions for volumetric modeling.
UNETR++~\cite{shaker2024unetrpp} and Slim UNETR~\cite{pang2024slim} improve attention-based segmentation efficiency.
Recent lightweight designs explore state-space modeling~\cite{liao2024lightm}, parameter aggregation~\cite{yu2025superlightnet}, learned spatial anchors~\cite{Tyagi2026LightMedSeg}, and expert-based fusion~\cite{zhou2026m}.
These approaches primarily improve feature computation in compact architectures, emphasizing per-scan computational efficiency.
MemoryPSI complements these architecture-centric designs by maintaining reusable structural information in a fixed-size persistent state outside trainable parameters for evidence-conditioned reuse (Fig.~\ref{fig:motivation}, right).

\noindent\textbf{Adaptive fusion and structural priors.}
Adaptive fusion regulates medical features through attention~\cite{schlemper2019attention},
background-referenced contrast~\cite{zhou2026cham},
feature similarity~\cite{zhou2026napscaf}, and
input-conditioned aggregation~\cite{ding2026dynamicfusion}.
Anatomical constraints~\cite{oktay2018anatomically},
topological supervision~\cite{clough2022topological},
and boundary losses~\cite{kervadec2021boundary}
provide complementary structural guidance.
Sim-MPNet~\cite{Tang2025SimMPNet} and
AIC-Net~\cite{Jeon2025AICNet} further incorporate
category prototypes and patient-adaptive anatomical priors. Unlike category-oriented prototype memories and patient-adaptive anatomical priors, MemoryPSI maintains a compact, class-agnostic regional state outside gradient-based optimization. Patient-conditioned retrieval selects relevant stored information; bounded correction controls its contribution to current evidence. Matched Base--NoConso--Full comparisons isolate state consolidation benefits from the added interaction pathway.

\noindent\textbf{Representation learning and memory.}
Pretraining learns reusable representations from
medical~\cite{zhou2021genesis,ma2024medsam,hu2026dino}
and natural images~\cite{caron2021dino,oquab2023dinov2}.
Feature storage supports contrastive learning~\cite{wang2021pixelcontrast}
and prototype segmentation~\cite{zhou2022prototype}.
Memory Networks~\cite{weston2014memory},
Space-Time Memory Networks~\cite{oh2019stm}, and
XMem~\cite{cheng2022xmem} enable memory retrieval,
while Mean Teacher~\cite{tarvainen2017mean}
and MoCo~\cite{he2020moco} use momentum-based maintenance. 
EMANet~\cite{li2019expectation} maintains moving-average
bases for iterative EM-based feature reconstruction.
In contrast, MemoryPSI maintains fixed-size, class-agnostic
regional states from corrected 3D features through
non-gradient consolidation. Evidence-conditioned retrieval
selects relevant stored information, while structure-guided
bounded correction controls its influence on patient-specific
features.

\begin{figure*}[t]
    \centering
    \includegraphics[width=\textwidth]{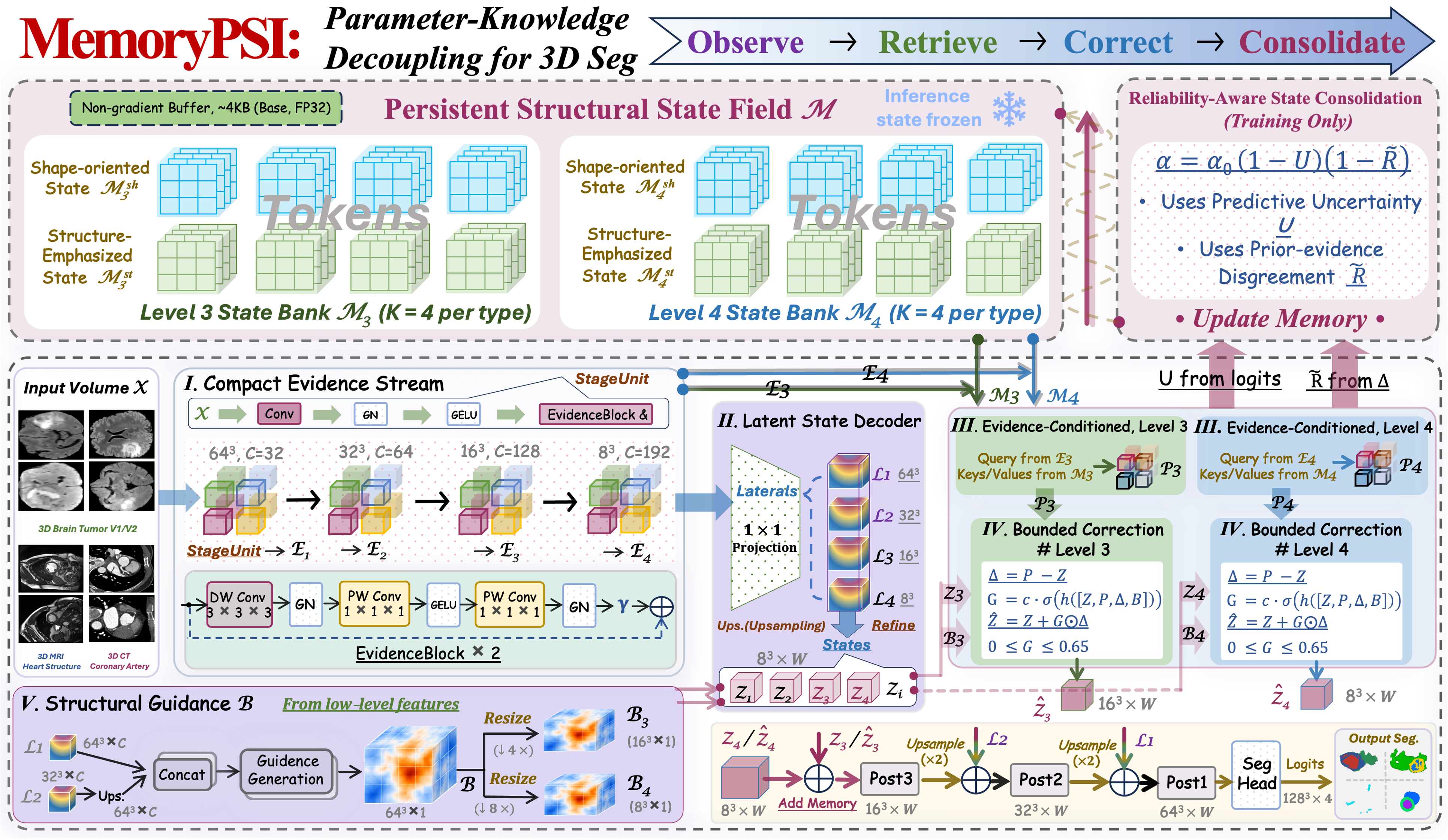}
    \captionsetup{aboveskip=2pt}
    \caption{\textbf{Overview of MemoryPSI.} The compact evidence pathway extracts multi-scale evidence $\mathbf{E}_s$ and semantic states $\mathbf{Z}_3,\mathbf{Z}_4$. At each level, $\mathbf{E}_l$ queries the persistent structural state $\mathbf{M}_l$ to retrieve a prior $\mathbf{P}_l$, which bounded correction merges into $\mathbf{Z}_l$ under the structural guidance $\mathbf{B}$. The corrected states are decoded into the segmentation. During training, reliability-aware consolidation writes the corrected states back into $\mathcal{M}$, and at inference the state is frozen.}
    \label{fig:overview}
\end{figure*}

\section{Method}
\label{sec:method}

\subsection{Method Overview}
\label{sec:method_overview}
\label{sec:overview}
\label{sec:observe}
MemoryPSI separates the cohort features a compact medical segmenter retains from the computation that uses them. Given $X\in\mathbb R^{C_{\mathrm{in}}\times D\times H\times W}$, it predicts voxel logits $O\in\mathbb R^{C\times D\times H\times W}$ through $O=F_\theta(X;\mathcal M)$. Parameters $\theta$ transform patient evidence; fixed-size state $\mathcal M$ stores training-batch summaries. \emph{Parameter--knowledge decoupling} denotes their separate update rules: segmentation gradients optimize $\theta$, while detached features maintain $\mathcal M$.

The workflow follows \emph{Observe $\rightarrow$ Retrieve $\rightarrow$ Correct $\rightarrow$ Consolidate} (Fig.~\ref{fig:overview}). The Compact Evidence Stream first forms $E_1,\ldots,E_4$ independently of the stored state. Default configurations use four stride-two stages with channels $(d/2,d,2d,3d)$ and two depthwise--pointwise residual blocks per stage. The Latent State Decoder projects these features to width $d$, yielding laterals $L_l$ and current-volume states $Z_4=f_4(L_4)$ and $Z_3=f_3(L_3+\Up(Z_4))$. Here $\Up$ denotes trilinear resizing to the receiving grid. State interaction modifies only $Z_3,Z_4$; $L_1,L_2$ retain a direct high-resolution path for patient-specific detail. For $128^3$ inputs, the interaction grids are $16^3$ and $8^3$. Tiny, Small, Base and Large use $d=32,48,64,80$, respectively. Detailed network operations and persistent-state construction are provided in Supplementary Material (\textit{Supplementary Sec.~\ref{sec:supp_architecture}})

Prediction reads the state before consolidation writes the current batch. The following two mechanisms control how history influences a patient and how that patient's features enter the retained history.

\subsection{Prior-State Integration}
\label{sec:retrieve}
\label{sec:correct}
\label{sec:interaction}
\label{sec:theory}

A cohort state is shared across patients. Its relevance nevertheless varies spatially with the current scan, motivating separate controls for \emph{feature selection} and \emph{correction strength}. We refer to evidence-conditioned retrieval and structure-guided bounded correction collectively as \emph{Prior-State Integration (PSI)}, which enables patient-adaptive reuse of the persistent structural state.

\emph{Persistent Structural State Field (PSF).}
At levels $l\in\{3,4\}$, Shape-oriented State $\mathcal M_l^{\mathrm{sh}}$ and Structure-Emphasized State $\mathcal M_l^{\mathrm{st}}$ each store $K=4$ vectors in $\mathbb R^d$. Their unweighted and guidance-weighted pooling rules appear in Sec.~\ref{sec:consolidate}. The class-agnostic bank $\mathcal M_l=[\mathcal M_l^{\mathrm{sh}};\mathcal M_l^{\mathrm{st}}]\in\mathbb R^{2K\times d}$ is initialized from $\mathcal N(0,0.02^2)$ and maintained outside backpropagation. Two levels store $4Kd$ scalars, or 1,024 FP32 values and 4\,KiB for MemoryPSI-B.

\emph{Evidence-Conditioned Retrieval.}
Evidence supplies spatial queries; stored vectors supply keys and values. For $N_l$ locations and learned projections $q_l,k_l,v_l$,
\begin{equation}
\begin{split}
Q_l&=q_l(E_l)\in\mathbb R^{N_l\times d},\\
A_l&=\operatorname{softmax}_{\mathrm{slots}}
 \!\left(Q_l k_l(\mathcal M_l)^\top/\sqrt d\right),\\
P_l&=o_l\!\left(A_l v_l(\mathcal M_l)\right).
\end{split}
\label{eq:retrieve}
\end{equation}
Both levels query a detached pre-update snapshot using original evidence. The map $o_l$ restores the spatial grid and applies a pointwise convolution, GroupNorm and GELU. Attention products cost $O(N_lKd)$; network profiles additionally include projections and decoding.

\emph{Structural Guidance (SG)} forms $B=\sigma(h_B([L_1,\Up(L_2)]))$ from low-level features and resizes it to $B_l$. Segmentation gradients train this one-channel response. \emph{Bounded Correction (BSI)} scales the prior--evidence innovation $\Delta_l=P_l-Z_l$ at each channel and spatial location:
\begin{equation}
\begin{split}
G_l&=c\,\sigma\!\left(h_l([Z_l,P_l,\Delta_l,B_l])\right),\\
\widehat Z_l&=Z_l+G_l\odot\Delta_l,\qquad c=0.65.
\end{split}
\label{eq:correction}
\end{equation}
The gain network $h_l$ contains a pointwise projection, one residual block and an output projection. Each level receives one correction; $G_l$ specifies the accepted fraction of $\Delta_l$.

The gain assigns a bounded weight to the retrieved target in an evidence-anchored quadratic problem~\cite{parikh2014proximal}.
\begin{theorem}[Evidence-anchored integration]
\label{thm:bounded}
Fix finite realized features $z,p\in\mathbb R^n$ and a gain $g\in[0,c]^n$, where $0\le c<1$. With $\lambda_i=g_i/(1-g_i)$, the corrected feature $\widehat z=z+g\odot(p-z)$ uniquely minimizes
\begin{equation}
J(u)=\frac12\|u-z\|_2^2+
\frac12\sum_{i=1}^n\lambda_i(u_i-p_i)^2.
\label{eq:objective}
\end{equation}
The weights obey $0\le\lambda_i\le c/(1-c)$, with the following bounds for every $q\in[1,\infty]$:
\begin{equation}
\|\widehat z-z\|_q\le c\|p-z\|_q,
\qquad
\|\widehat z-p\|_q\le\|z-p\|_q.
\label{eq:bounds}
\end{equation}
\end{theorem}
\begin{proof}
The diagonal Hessian has entries $1+\lambda_i>0$, so $J$ is strictly convex. Its stationary point satisfies
\begin{equation}
\begin{split}
0&=(u_i-z_i)+\lambda_i(u_i-p_i),\\
u_i&=\frac{z_i+\lambda_i p_i}{1+\lambda_i}
     =(1-g_i)z_i+g_i p_i=\widehat z_i.
\end{split}
\label{eq:stationary}
\end{equation}
Monotonicity of $g/(1-g)$ on $[0,1)$ gives the weight bound. The identities $\widehat z-z=g\odot(p-z)$ and $\widehat z-p=(1-g)\odot(z-p)$ imply Eq.~\eqref{eq:bounds} by componentwise norm monotonicity. The squared target discrepancy decreases by
\begin{equation}
\begin{split}
&\|z-p\|_2^2-\|\widehat z-p\|_2^2\\
&\quad=\sum_i g_i(2-g_i)(p_i-z_i)^2\ge0.
\end{split}
\label{eq:dissipation}
\qedhere
\end{equation}
\end{proof}

The cap preserves an evidence coefficient of at least 0.35 per coordinate and bounds the quadratic prior penalty weight by $13/7$. Structural Guidance $B$ provides context, Correction Gain $G_l$ specifies the accepted fraction, and Prior--Evidence magnitude $|\Delta_l|$ measures the proposed change (Fig.~\ref{fig:finvis}; Table~\ref{tab:mechanism}). Post3 combines $\widehat Z_3+\Up(\widehat Z_4)$; Post2 and Post1 add $L_2,L_1$. Refinement and class projection restore input-resolution logits.

\subsection{Reliability-Aware State Consolidation}
\label{sec:consolidate}
\label{sec:consolidation}
A finite state must retain earlier information while admitting new patient features. Reliability-Aware State Consolidation (CCS) uses regional pooling to define \emph{retained content} and two batch-level reliability signals to control \emph{write strength}.

Let $\mathcal P_j$ denote cell $j$ of adaptive $2\times2\times2$ average pooling in depth--height--width order. The implementation retains the first four cells, corresponding to the first pooled depth bin. 
The full eight-cell alternative is evaluated in the ablation studies. For batch index $b$, the two candidates are
\begin{equation}
\begin{split}
T_{l,j}^{\mathrm{sh}}&=\Avg_b\,\mathcal P_j(\widehat Z_{l,b}),\\
T_{l,j}^{\mathrm{st}}&=\Avg_b\frac{\mathcal P_j(B_{l,b}\widehat Z_{l,b})}
 {\max\{\mathcal P_j(B_{l,b}),10^{-4}\}}.
\end{split}
\label{eq:tokens}
\end{equation}
Unweighted pooling preserves regional averages; normalized SG weighting emphasizes selected locations within each cell before batch averaging. Both candidates summarize corrected features in crop-relative spatial bins.

The common write rate uses mean normalized voxelwise entropy $U\in[0,1]$ and mean absolute innovation $R=\tfrac12\sum_{l=3}^4\Avg_{b,c,v}|\Delta_l(b,c,v)|$. Entropy is computed from output class probabilities and normalized by $\log C$. With $\widetilde R=R/(1+R)$ and $\alpha_0=0.02$,
\begin{equation}
\begin{split}
\alpha_t&=\alpha_0(1-U)(1-\widetilde R)
         =\alpha_0\frac{1-U}{1+R},\\
\mathcal M_{t+1}&=(1-\alpha_t)\mathcal M_t
                 +\alpha_t\,\sg(T_t).
\end{split}
\label{eq:consolidation}
\end{equation}
Here $T_t$ stacks both state types and levels, and $\sg$ denotes stop-gradient. Entropy and disagreement attenuate one batch-level write rate; SG supplies spatial weighting. Candidates and rate signals are detached.

For vectorized finite states and candidates, every $q$-norm with $q\in[1,\infty]$ obeys
\begin{equation}
\begin{split}
\|\mathcal M_{t+1}-\mathcal M_t\|_q
 &=\alpha_t\|T_t-\mathcal M_t\|_q\\
 &\le\alpha_0\|T_t-\mathcal M_t\|_q.
\end{split}
\label{eq:drift}
\end{equation}
Unrolling $n$ updates gives
\begin{equation}
\begin{split}
\mathcal M_n&=w_0\mathcal M_0+\sum_{t=0}^{n-1}w_{t+1}T_t,\\
w_0&=\prod_{j=0}^{n-1}(1-\alpha_j),\quad
w_{t+1}=\alpha_t\prod_{j=t+1}^{n-1}(1-\alpha_j).
\end{split}
\label{eq:history}
\end{equation}
Empty products equal one. The weights are nonnegative, and each update preserves their unit sum through $(1-\alpha_t)\cdot1+\alpha_t=1$. Thus $\mathcal M_n$ lies in the convex hull of its initialization and past candidates. If their norms are bounded by $B_0$, the triangle inequality gives $\|\mathcal M_n\|_q\le B_0$. The identities hold along the realized training trajectory.

At retrieval, the current linear value projection $v_l$ and realized attention $A_l$ distribute over this history:
\begin{equation}
\begin{split}
A_lv_l(\mathcal M_{l,n})
={}&w_0A_lv_l(\mathcal M_{l,0})\\
 &+\sum_{t=0}^{n-1}w_{t+1}A_lv_l(T_{l,t}).
\end{split}
\label{eq:history_readout}
\end{equation}
Temporal weights compress history into slots; current-image attention mixes these slots before the nonlinear map $o_l$. This separates retained content from the transformations that make it useful. The capacity and width studies (Tables~\ref{tab:capacity},~\ref{tab:caps}; Fig.~\ref{fig:vis2}) test this interaction. Encoder changes at fixed $d$ preserve state size; $d$ sets feature and memory widths.

Base uses the evidence and decoding pathway. NoConso adds PSF, retrieval, SG and BSI but fixes $\alpha_t=0$, retaining $\mathcal M_0$; Full applies CCS. Full--NoConso tests the complete consolidation rule at matched architecture and inference cost. Algorithm~\ref{alg:memorypsi} specifies the read/write order. Cross-entropy and Dice train the active pathways. Evaluation, including test-time augmentation, uses fixed parameters and state. \textit{HD95 is reported in mm across all datasets.}

\begin{algorithm}[t]
\caption{MemoryPSI training and inference}
\label{alg:memorypsi}
\begin{algorithmic}[1]
\Require $X$, parameters $\theta$, state $\mathcal M_t$; target $Y$ in training
\State $E\gets\operatorname{Evidence}_\theta(X)$
\State $(L,Z_3,Z_4)\gets\operatorname{Latent}_\theta(E)$
\State $B\gets\operatorname{SG}_\theta(L_1,L_2)$
\State $\mathcal M^{\mathrm r}\gets\sg(\operatorname{copy}(\mathcal M_t))$
\For{$l\in\{3,4\}$}
\State $B_l\gets\Up_l(B)$
\State $P_l\gets\operatorname{Retrieve}_\theta(E_l,\mathcal M_l^{\mathrm r})$ \hfill Eq.~\eqref{eq:retrieve}
\State $(\widehat Z_l,G_l,\Delta_l)\gets\operatorname{BSI}_\theta(Z_l,P_l,B_l)$
\EndFor
\State $F\gets\operatorname{Decode}_\theta(L_1,L_2,\widehat Z_3,\widehat Z_4)$
\State $O\gets\Up_X(\operatorname{Head}_\theta(F))$
\If{training}
\State $T_t\gets\operatorname{Pool}(\sg(\widehat Z),\sg(B))$ \hfill Eq.~\eqref{eq:tokens}
\State $(U,R)\gets\sg\bigl(U(O),R(\Delta)\bigr)$
\State $\alpha_t\gets0.02(1-U)/(1+R)$
\State $\mathcal M_{t+1}\gets(1-\alpha_t)\mathcal M_t+\alpha_t\sg(T_t)$
\State $\theta\gets\operatorname{Update}(\theta,\nabla_\theta\mathcal L_{\mathrm{seg}}(O,Y))$
\EndIf
\State \Return $O$
\end{algorithmic}
\end{algorithm}

\noindent\textbf{Training and inference.}
\ During training, the parameters $\theta$ are optimized by back-propagation, while $\mathcal{M}$ evolves only through Eq.~\ref{eq:consolidation}.
At inference, consolidation is switched off and retrieval and correction operate on the frozen state.

\section{Experiments}

\noindent\textbf{Datasets.}
We evaluate on four 3D datasets: BraTS2023 and BraTS2019~\citep{menze2015brats, baid2023brats2023, bakas2019brats} (multimodal brain tumor MRI images), ACDC~\citep{bernard2018acdc} (cardiac MRI images), and ImageCAS~\citep{zeng2023imagecas} (coronary artery CT images). BraTS2023 and ACDC use patient-level 7:1:2 train/validation/evaluation (TVE) splits, ImageCAS uses a case-level 7:1:2 TVE split, and BraTS2019 follows five-fold patient-level cross-validation. Inputs are $128^3$ volumes for BraTS, $32\times128\times128$ for ACDC, and $128^3$ crops for ImageCAS.

\noindent\textbf{Implementation Details and Baselines.}
We compare with 3D U-Net~\citep{brox20163d}, nnUnet~\citep{isensee2021nnu}, SegResNet~\citep{myronenko20183d}, TransBTS~\citep{wang2021transbts}, SwinUNETR~\citep{hatamizadeh2021swin}, SwinUNETR-V2~\citep{he2023swinunetr}, SegMamba~\citep{xing2024segmamba}, pre-trained DINO-Med3D~\citep{hu2026dino} (which uses two-stage training, with 2.5D slice-wise adaptation followed by volumetric 3D segmentation), and lightweight baselines including LightM-Unet~\citep{liao2024lightm}, SuperLightNet~\citep{yu2025superlightnet}, and M4Fuse~\citep{zhou2026m}. All models are trained with the AdamW optimizer with cosine learning-rate scheduling, with dataset-specific batch sizes and training budgets. Retrained baselines follow matched preprocessing and evaluation protocols within each dataset. Training configurations and objectives, data preparation (e.g.\ ImageCAS cropping), TTA, and statistical evaluation protocols (e.g.\ HD95 units) are detailed in \textit{Supplementary Secs.~\ref{sec:supp_impl} and ~\ref{sec:supp_eval_reporting}}.

\subsection{Comparison with Existing Methods}

\begin{table*}[t]
    \centering
    \setlength{\tabcolsep}{3.0pt}
    \renewcommand{\arraystretch}{1.05} 
    \captionsetup{aboveskip=2pt}
    \caption{Comparison on \textbf{BraTS2023}, left block, and \textbf{BraTS2019}, right block. * marks a pre-trained model.}
    \label{tab:brats}
    \resizebox{1.0\textwidth}{!}{  
        \begin{tabular}{lcc|cccccccc|cccccccc}
            \multirow{2}{*}{Methods} & \multirow{2}{*}{\shortstack{\textit{Params}\\ \textit{(M)}}} & \multirow{2}{*}{\shortstack{\textit{FLOPs}\\ \textit{(G)}}} & \multicolumn{4}{c}{\underline{\textit{Dice}↑\ \textit{(\%)}}} & \multicolumn{4}{c|}{\underline{\textit{HD95}↓\ \textit{(mm)}}} & \multicolumn{4}{c}{\underline{\textit{Dice}↑\ \textit{(\%)}}} & \multicolumn{4}{c}{\underline{\textit{HD95}↓\ \textit{(mm)}}} \\ 
            
            & & & WT & TC & ET & Avg & WT & TC & ET & Avg & WT & TC & ET & Avg & WT & TC & ET & Avg \\ 
            \cmidrule[0.5pt]{1-19}

            \multicolumn{19}{c}{\cellcolor{p}\textit{(Medical 3D Models)}}\\

            3D U-Net & 12.34 & 990.82 & 89.79 & 89.32 & 81.28 & 86.79 & 4.69 & 3.41 & 2.88 & 3.66 & 84.72 & 74.07 & 67.49 & 75.42 & 8.81 & 13.58 & 13.43 & 11.94 \\ 
            
            nnUnet & 31.19 & 384.82 & 90.83 & 89.77 & 85.60 & 88.73 & 3.18 & 2.62 & 2.59 & 2.79 & 87.43 & 79.71 & \textcolor{pinkbold}{\textbf{76.79}} & 81.31 & 4.87 & 5.16 & 5.29 & 5.10 \\ 

            SegResNet & 18.80 & 1169.30 & 91.11 & 92.48 & 85.01 & 89.53 & 3.60 & 2.48 & 2.55 & 2.87 & 88.71 & 82.03 & 74.28 & 81.67 & 3.98 & 5.47 & 5.58 & 5.01 \\ 
            
            TransBTS & 32.99 & 527.46 & 90.28 & 89.03 & 82.42 & 87.24 & 4.87 & 3.38 & 2.65 & 3.63 & 87.52 & 79.23 & \textcolor{blue}{\textbf{76.22}} & 80.99 &  4.68 &  4.98 &  \textcolor{blue}{\textbf{3.99}} & 4.55 \\ 

            SwinUNETR & 62.19 & 1584.37 & 90.91 & 92.32 & 85.17 & 89.46 & 3.82 & 2.61 & 2.37 & 2.93 & 88.56 & 80.73 & 75.82 & 81.70 & 4.00 & 4.93 & 5.17 & 4.70 \\ 

            SwinUNETRV2 & 72.77 & 1710.47 & 91.39 & 92.99 & 85.53 & 89.97 & 3.44 & 2.32 & 2.23 & 2.66 & 88.79 & 81.23 & 76.02 & 82.01 & 3.96 & 4.72 & 4.99 & 4.56 \\ 
            
            SegMamba & 66.90 & 3165.17 & \textcolor{blue}{\textbf{91.66}} & 93.14 & 86.00 & 90.26 & 3.27 & 2.20 & 2.18 & 2.55 & 89.10 & 82.24 & 75.71 & 82.35 & 4.27 & 5.64 & 5.77 & 5.22 \\ 

            *DINO-Med3D & 107.08 & 5298.40 & 91.28 & 92.87 & 85.44 & 89.86 & 3.20 & 2.22 & 2.26 & 2.56 & 88.66 & 81.87 & 76.00 & 82.17 & 3.88 & 4.92 & 5.05 & 4.61 \\ 
            
            \multicolumn{19}{c}{\cellcolor{p}\textit{(Medical Lightweight 3D Models)}}\\
  
            LightM-Unet & 4.94 & 158.75 & 89.55 & 90.21 & 83.78 & 87.85 & 4.66 & 3.02 & 2.69 & 3.45 & 88.70 & 80.20 & 72.43 & 80.44 & 4.68 & 5.17 & 4.67 & 4.84 \\ 
            
            SuperLightNet & 2.97 & 92.65 & 91.36 & 92.28 & 85.56 & 89.73 & 3.21 & 2.24 & 2.14 & 2.53 & 88.54 & 80.64 & 74.32 & 81.16 & 4.74 & 6.35 & 5.33 & 5.47 \\ 
        
            M4Fuse-T & 0.29 & 101.66  & 89.46 & 89.88 & 82.24 & 87.19 & 4.73 & 3.19 & 2.74 & 3.55 & 88.31 & 81.00 & 72.95 & 80.75 & 3.70 & 4.88 & 4.07 & 4.21 \\ 
            
            M4Fuse-S & 0.63 & 218.56 & 90.20 & 92.06 & 84.45 & 88.90 & 4.22 & 2.57 & 2.50 & 3.09 & 88.66 & 82.12 & 74.38 & 81.72 & 5.58 & 5.33 & 4.39 & 5.10 \\ 
            
            M4Fuse-B & 1.11 & 380.57 & 90.91 & 92.25 & 85.23 & 89.46 & 3.31 & 2.58 & 2.32 & 2.73 & 89.31 & 82.69 & 75.16 & 82.38 & 4.14 & 4.64 & 4.75 & 4.51 \\ 
            
            M4Fuse-L & 2.45 & 840.03 & 91.01 & 92.92 & \textcolor{blue}{\textbf{86.78}} & 90.23 & \textcolor{blue}{\textbf{3.08}} & 2.29 & 2.15  & 2.50 & 88.89 & 81.74 & 75.51 & 82.04 & 3.30 & 4.50 & 4.30 & 4.03 \\ 

            \multicolumn{19}{c}{\cellcolor{tong}\textit{(Ours: Memory-Guided Information Reuse})}\\
               
            \cellcolor{tong}MemoryPSI-T & \cellcolor{tong}0.42 & \cellcolor{tong}11.13 & \cellcolor{tong}90.30 & \cellcolor{tong}90.40 & \cellcolor{tong}82.02 & \cellcolor{tong}87.57 & \cellcolor{tong}3.87 & \cellcolor{tong}2.66 & \cellcolor{tong}2.42 & \cellcolor{tong}2.98 & \cellcolor{tong}87.71 & \cellcolor{tong}79.82 & \cellcolor{tong}72.15 & \cellcolor{tong}79.89 & \cellcolor{tong}3.82 & \cellcolor{tong}4.64 & \cellcolor{tong}5.10 & \cellcolor{tong}4.52 \\ 

            \cellcolor{tong}MemoryPSI-S & \cellcolor{tong}0.93 & \cellcolor{tong}21.78 & \cellcolor{tong}90.65 & \cellcolor{tong}93.37 & \cellcolor{tong}84.79 & \cellcolor{tong}89.60 & \cellcolor{tong}3.95 & \cellcolor{tong}2.25 & \cellcolor{tong}2.17 & \cellcolor{tong}2.79 & \cellcolor{tong}88.82 & \cellcolor{tong}81.52 & \cellcolor{tong}75.00 & \cellcolor{tong}81.78 & \cellcolor{tong}3.51 & \cellcolor{tong}4.33 & \cellcolor{tong}4.84 & \cellcolor{tong}4.23 \\ 

            \cellcolor{tong}MemoryPSI-B & \cellcolor{tong}1.64 & \cellcolor{tong}35.82 & \cellcolor{tong}91.41 & \cellcolor{tong}\textcolor{blue}{\textbf{93.55}} & \cellcolor{tong}85.94 & \cellcolor{tong}\textcolor{blue}{\textbf{90.30}} & \cellcolor{tong}3.17 & \cellcolor{tong}\textcolor{pinkbold}{\textbf{2.12}} & \cellcolor{tong}\textcolor{blue}{\textbf{2.10}} & \cellcolor{tong}\textcolor{blue}{\textbf{2.46}} & \cellcolor{tong}\textcolor{blue}{\textbf{89.87}} & \cellcolor{tong}\textcolor{blue}{\textbf{82.81}} & \cellcolor{tong}74.96 & \cellcolor{tong}\textcolor{blue}{\textbf{82.55}} & \cellcolor{tong}\textcolor{blue}{\textbf{3.01}} & \cellcolor{tong}\textcolor{blue}{\textbf{3.74}} & \cellcolor{tong}4.12 & \cellcolor{tong}\textcolor{blue}{\textbf{3.62}} \\
            
            \cellcolor{tong}MemoryPSI-L & \cellcolor{tong}2.54 & \cellcolor{tong}53.25 & \cellcolor{tong}\textcolor{pinkbold}{\textbf{91.84}} & \cellcolor{tong}\textcolor{pinkbold}{\textbf{94.01}} & \cellcolor{tong}\textcolor{pinkbold}{\textbf{88.11}} & \cellcolor{tong}\textcolor{pinkbold}{\textbf{91.32}} & \cellcolor{tong}\textcolor{pinkbold}{\textbf{2.70}} & \cellcolor{tong}\textcolor{blue}{\textbf{2.15}} & \cellcolor{tong}\textcolor{pinkbold}{\textbf{2.06}} & \cellcolor{tong}\textcolor{pinkbold}{\textbf{2.30}} & \cellcolor{tong}\textcolor{pinkbold}{\textbf{90.81}} & \cellcolor{tong}\textcolor{pinkbold}{\textbf{83.84}} & \cellcolor{tong}76.12 & \cellcolor{tong}\textcolor{pinkbold}{\textbf{83.59}} & \cellcolor{tong}\textcolor{pinkbold}{\textbf{2.72}} & \cellcolor{tong}\textcolor{pinkbold}{\textbf{3.42}} & \cellcolor{tong}\textcolor{pinkbold}{\textbf{3.78}} & \cellcolor{tong}\textcolor{pinkbold}{\textbf{3.31}} \\
        \end{tabular}
        }   
    \end{table*}

\noindent\textbf{Brain tumor segmentation.}
Table~\ref{tab:brats} compares methods on BraTS2023 and
BraTS2019 for whole tumor (WT), tumor core (TC), and
enhancing tumor (ET) segmentation.
On BraTS2023, MemoryPSI-B matches SegMamba in average
Dice (90.30\% vs. 90.26\%) with only 1.64M parameters
and approximately 1/88 of its FLOPs.
MemoryPSI-L achieves the highest average Dice (91.32\%)
and lowest average HD95 (2.30 mm) among compared methods.
Across all four matched scales, MemoryPSI outperforms
M4Fuse while requiring roughly an order of magnitude
fewer FLOPs.
Under five-fold cross-validation on BraTS2019,
MemoryPSI-L again achieves the best average Dice
(83.59\%) and HD95 (3.31 mm).

\begin{table}[t]
    \centering
    \setlength{\tabcolsep}{4.0pt}
    \renewcommand{\arraystretch}{1.1}
    \captionsetup{aboveskip=2pt}
    \caption{Comparison on \textbf{ACDC}, left block, and \textbf{ImageCAS}, right block. * marks a pre-trained model. Dice (\%); HD95 (mm).}
    \label{tab:acdc}
    \resizebox{\columnwidth}{!}{
    \begin{tabular}{l|cccccc|cc}
            \multirow{2}{*}{Methods} & \multicolumn{3}{c}{\underline{\textit{Dice}↑}} & \multicolumn{3}{c|}{\underline{\textit{HD95}↓}} & \underline{\textit{Dice}↑} & \underline{\textit{HD95}↓}\\
             & RV & MYO & LV & RV & MYO & LV & CA & CA\\
        \cmidrule[0.5pt]{1-9}
        3D U-Net & 69.99 & 69.57 & 82.63  & 30.78 & 12.58 & 10.94 & 67.55 & 13.31\\
        SegResNet & 74.02 & 70.16 & 85.80  & \textcolor{blue}{\textbf{15.22}} & 8.89 & \textcolor{blue}{\textbf{8.12}} & 70.32 & 12.65\\
        SwinUNETR & 68.54 & 73.13 & 83.30  & 44.80 & 10.32 & 9.32 & 70.25 & 11.75\\
        SegMamba & 70.16 & 73.06 & 83.93  & 26.95 & 11.99 & 11.32 & \textcolor{blue}{\textbf{70.82}} & \textcolor{blue}{\textbf{10.70}}\\
        *DINO-Med3D & \textcolor{pinkbold}{\textbf{83.21}} & \textcolor{pinkbold}{\textbf{80.66}} & \textcolor{pinkbold}{\textbf{90.35}} & 15.74 & \textcolor{pinkbold}{\textbf{7.35}} & 10.57 & 68.44 & 14.43\\
        \midrule
        LightM-Unet & 50.91 & 61.35 & 75.46 & 74.44 & 25.26 & 25.74 & 63.90 & 18.01\\
        SuperLightNet & 67.94 & 68.23 & 83.42 & 30.23 & 11.20 & 11.21 & 68.99 & 11.85\\
        M4Fuse-B & 71.52 & 73.42 & 84.27 & 42.69 & 13.86 & 9.55 & 69.61 & 11.64\\
        \midrule
        \cellcolor{tong}MemoryPSI-B
        & \cellcolor{tong}\textcolor{blue}{\textbf{77.20}} & \cellcolor{tong}\textcolor{blue}{\textbf{73.54}} & \cellcolor{tong}\textcolor{blue}{\textbf{86.99}} & \cellcolor{tong}\textcolor{pinkbold}{\textbf{12.90}} & \cellcolor{tong}\textcolor{blue}{\textbf{8.86}} & \cellcolor{tong}\textcolor{pinkbold}{\textbf{7.99}} & \cellcolor{tong}\textcolor{pinkbold}{\textbf{70.98}} & \cellcolor{tong}\textcolor{pinkbold}{\textbf{10.47}}\\
    \end{tabular}
    }
\end{table}

\noindent\textbf{Cardiac and coronary segmentation.}
To assess performance beyond brain tumors, we evaluate
on ACDC and ImageCAS (Table~\ref{tab:acdc}).
On ACDC, MemoryPSI-B achieves the highest Dice among
lightweight models for the right ventricle (RV),
myocardium (MYO), and left ventricle (LV), together
with the lowest HD95 for RV and LV among all
compared methods.
Pre-trained DINO-Med3D achieves higher Dice on ACDC.
On ImageCAS, MemoryPSI-B achieves the best Dice
(70.98\%) and HD95 (10.47), narrowly surpassing
SegMamba (70.82\%, 10.70).
These results support the effectiveness of MemoryPSI
across distinct anatomical targets and MRI/CT imaging.

Detailed TVE results on BraTS2023, ACDC, and ImageCAS, five-fold cross-validation results on BraTS2019, and
qualitative segmentation visualizations comparing different methods are provided in \textit{Supplementary Sec.~\ref{sec:supp_additional_results}}.

\subsection{Deployment Efficiency}

Parameter count alone does not determine deployment cost, so we also measure FLOPs, GPU memory, and latency in Table~\ref{tab:efficiency}.
All methods are measured on NVIDIA 3090 GPUs with a $128^3$ input, batch size 1, and FP32 precision, and latency is averaged over 100 runs after 30 warm-up iterations.
All four MemoryPSI variants require fewer FLOPs, less GPU memory, and lower latency than every non-MemoryPSI baseline. Relative to SuperLightNet, MemoryPSI-B uses about half the parameters, about a quarter of the total memory, and one third of the latency.
In contrast, several lightweight baselines with few parameters still consume more memory or time than classic heavy models.
MemoryPSI-L stays within a similar budget while delivering its highest accuracy, so the extra capacity remains practical to deploy.

\begin{table}[t]
    \centering
    \setlength{\tabcolsep}{2.8pt}
    \renewcommand{\arraystretch}{1.05}
    \captionsetup{aboveskip=2pt}
    \caption{Efficiency at $128^3$ input resolution. TM: total memory. IM: inference memory. PAM: peak incremental activation memory. Lat.: average GPU inference latency. $^\dagger$107.08M total and 21.42M trainable parameters.}
    \label{tab:efficiency}
    \resizebox{\columnwidth}{!}{
    \begin{tabular}{lcccccc}
        \multirow{2}{*}{Methods} & Params & FLOPs & TM & IM & PAM & Lat.\\
        & (M) & (G) & (MB) & (MB) & (MB) & (ms)\\
        \cmidrule[0.5pt]{1-7}
        3D U-Net        & 12.34 & 990.82  & 3978.00  & 2814.81  & 2702.75 & 99.53\\
        SegResNet       & 18.80 & 1169.30 & 2000.00  & 1755.82  & 1620.11 & 109.30\\
        TransBTS        & 32.99 & 527.46  & 2432.00 & 1482.19 & 1280.00 & 84.40\\
        SwinUNETR       & 62.19 & 1584.37 & 4870.00 & 4044.28 & 3726.78 & 224.75\\
        SwinUNETRV2       & 72.77 & 1710.47 & 4896.00 & 4087.37 & 3726.82 & 218.12\\
        SegMamba        & 66.90 & 3165.17 & 4334.00 & 3337.04 & 3005.61 & 259.70\\
        DINO-Med3D        & 107.08\textbf{$^\dagger$} & 5298.40 & 5306.00 & 3420.45 & 2938.11 & 696.53\\
        LightM-Unet     & 4.94  & 158.75  & 4760.00  & 4467.01  & 4376.00 & 293.96\\
        SuperLightNet  & 2.97  & 92.65   & 2654.00  & 1515.41  & 1440.00  & 154.43\\
        M4Fuse-T        & 0.29  & 101.66  & 1648.00   & 1008.51   & 935.24  & 100.66\\
        M4Fuse-S        & 0.63  & 218.56  & 2270.00  & 1478.36  & 1402.90  & 147.26\\
        M4Fuse-B        & 1.11  & 380.57  & 2994.00  & 1946.96  & 1870.59 & 162.75\\
        M4Fuse-L        & 2.45  & 840.03  & 3976.00  & 2503.57  & 2422.04 & 229.20\\
        \midrule
        \cellcolor{tong}MemoryPSI-T        & \cellcolor{tong}\textbf{0.42}  & \cellcolor{tong}\textbf{11.13}  & \cellcolor{tong}\textbf{382.00}  & \cellcolor{tong}\textbf{328.10}  & \cellcolor{tong}\textbf{254.31} & \cellcolor{tong}\textbf{26.24}\\
        \cellcolor{tong}MemoryPSI-S        & \cellcolor{tong}\textbf{0.93}  & \cellcolor{tong}\textbf{21.78}  & \cellcolor{tong}\textbf{674.00}  & \cellcolor{tong}\textbf{457.20}  & \cellcolor{tong}\textbf{381.47} & \cellcolor{tong}\textbf{50.78}\\
        \cellcolor{tong}MemoryPSI-B
        & \cellcolor{tong}\textbf{1.64} & \cellcolor{tong}\textbf{35.82}
        & \cellcolor{tong}\textbf{666.00} & \cellcolor{tong}\textbf{587.04} & \cellcolor{tong}\textbf{508.63} & \cellcolor{tong}\textbf{50.29}\\
        \cellcolor{tong}MemoryPSI-L        & \cellcolor{tong}\textbf{2.54}  & \cellcolor{tong}\textbf{53.25}  & \cellcolor{tong}\textbf{998.00}  & \cellcolor{tong}\textbf{767.62}  & \cellcolor{tong}\textbf{685.76} & \cellcolor{tong}\textbf{59.56}\\
    \end{tabular}}
\end{table}

\subsection{Ablation Studies}

\begin{table}[t]
    \centering
    \small
    \setlength{\tabcolsep}{7.0pt}
    \renewcommand{\arraystretch}{0.9}
    \captionsetup{aboveskip=2pt}
    \caption{Cumulative component ablation. Dice (\%); HD95 (mm).}
    \label{tab:ablation_main}
    \begin{adjustbox}{max width=\columnwidth,center}
    \begin{tabular}{l|cc|cc}
        \multirow{2}{*}{Variant} & \multicolumn{2}{c|}{\underline{\textit{BraTS2023}}} & \multicolumn{2}{c}{\underline{\textit{ACDC}}} \\
        & Dice & HD95 & Dice & HD95 \\
        \cmidrule[0.5pt]{1-5}
        Base & 89.50 & 3.14 & 77.86 & 11.59\\
        + PSF and retrieval & 89.59 & 2.99 & 77.94 & 12.56\\
        + BSI & 89.98 & 2.67 & 79.04 & 12.32\\
        + SG & \textcolor{blue}{\textbf{90.08}} & \textcolor{blue}{\textbf{2.57}} & \textcolor{blue}{\textbf{79.12}} & \textcolor{blue}{\textbf{11.17}}\\
        \cellcolor{tong}+ CCS (Ours) & \cellcolor{tong}\textcolor{pinkbold}{\textbf{90.30}} & \cellcolor{tong}\textcolor{pinkbold}{\textbf{2.46}} & \cellcolor{tong}\textcolor{pinkbold}{\textbf{79.24}} & \cellcolor{tong}\textcolor{pinkbold}{\textbf{\ 9.91}}
    \end{tabular}
    \end{adjustbox}
\end{table}

\begin{table}[t]
    \centering
    \small
    \setlength{\tabcolsep}{6.0pt}
    \renewcommand{\arraystretch}{0.9}
    \captionsetup{aboveskip=2pt}
    \caption{Fusion strategies. Dice (\%); HD95 (mm).}
    \label{tab:fusion}
    \begin{adjustbox}{max width=\columnwidth,center}
    \begin{tabular}{l|cc|cc}
        \multirow{2}{*}{Fusion} & \multicolumn{2}{c|}{\underline{\textit{BraTS2023}}} & \multicolumn{2}{c}{\underline{\textit{ACDC}}} \\
        & Dice & HD95 & Dice & HD95 \\
        \cmidrule[0.5pt]{1-5}
        Direct addition & 89.63 & 3.02 & 78.86 & 13.02\\
        Concatenation + Conv & 89.91 & 2.69 & 79.04 & 11.11\\
        Sigmoid gate & \textcolor{blue}{\textbf{90.11}} & \textcolor{blue}{\textbf{2.55}} & \textcolor{blue}{\textbf{79.23}} & \textcolor{blue}{\textbf{10.29}}\\
        \cellcolor{tong}BSI (Ours) & \cellcolor{tong}\textcolor{pinkbold}{\textbf{90.30}} & \cellcolor{tong}\textcolor{pinkbold}{\textbf{2.46}} & \cellcolor{tong}\textcolor{pinkbold}{\textbf{79.24}} & \cellcolor{tong}\textcolor{pinkbold}{\textbf{\ 9.91}}\\
    \end{tabular}
    \end{adjustbox}
\end{table}

\noindent\textbf{Component ablation.}
We progressively add PSF and retrieval with fixed-rate
consolidation, then BSI, SG, and full CCS.
Table~\ref{tab:ablation_main} shows substantial gains
from BSI and further Dice and HD95 improvements from SG.
On BraTS2023, the +SG variant with fixed-rate
consolidation achieves 90.08\% Dice
(vs.\ 89.71\% for NoConso-B) and 2.57\,mm HD95;
reliability-aware CCS improves these to 90.30\%
(+0.22 pp) and 2.46\,mm (-0.11\,mm).
On ACDC, CCS raises Dice from 79.12\% to 79.24\%
and reduces HD95 from 11.17 to 9.91\,mm.
These results indicate benefits from fixed-rate
state maintenance, with additional improvements
from reliability-aware modulation.

\noindent\textbf{Fusion strategy.}
Under matched settings, BSI outperforms direct addition,
concatenation followed by convolution, and uncapped
sigmoid gating on both datasets, particularly in HD95
(Table~\ref{tab:fusion}).
Combining both state groups improves Dice
(90.30\% vs.\ 90.04\%/90.12\%), while doubling state
storage ($K$: 4 to 8) adds only 0.02 pp.
With matched bank size and retrieval/correction pathways,
a trainable-token bank (TTB) yields 90.02/90.71 Dice at Base/Large, versus 90.30/91.32\% for MemoryPSI
(Full--TTB: +0.28/+0.61 pp). Detailed state-content, $K$-sensitivity, correction-cap, semantic-level, update-rule, and encoder--latent capacity analyses, together with trainable-token comparisons, are provided in \textit{Supplementary Secs.~\ref{sec:supp_ablation_interaction} and ~\ref{sec:supp_ttb}}, respectively.

\section{Analysis}
With the effectiveness of MemoryPSI established, we turn to why and when the persistent state helps: whether it merely compensates for limited capacity, and where the retrieved prior acts inside the network.

\begin{figure}[htbp]
    \centering
    \includegraphics[width=\columnwidth]{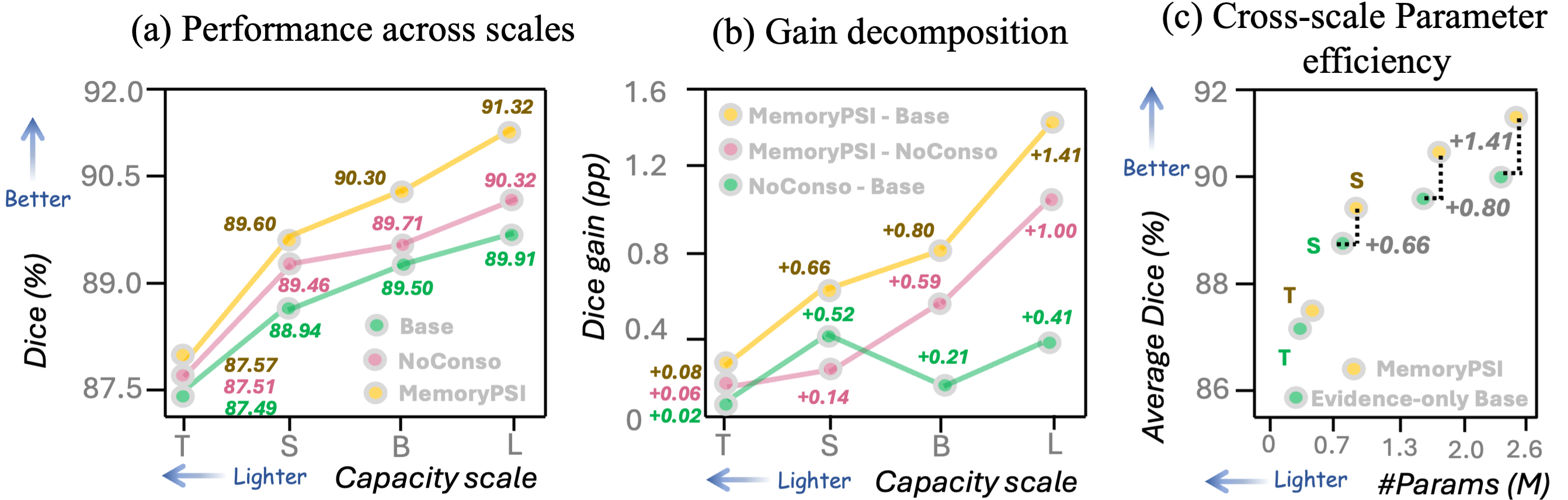}
    \captionsetup{aboveskip=2pt}
    \caption{\textbf{Capacity scaling on BraTS2023.} (a) Average Dice. (b) Gain decomposition in Dice points. (c) Dice versus parameters.}
    \label{fig:vis2}
\end{figure}

\subsection{Capacity-Dependent Benefit of Persistent State}
\label{sec:capacity}

\begin{table}[t]
    \centering
    \setlength{\tabcolsep}{3.0pt}
    \renewcommand{\arraystretch}{1.05}
    \captionsetup{aboveskip=2pt}
    \caption{Capacity scaling on BraTS2023.
    Base: evidence-only model. NoConso
    keeps the persistent state fixed.
    Enc.: widest encoder channel.
    $\Delta_{\mathrm{Base}}$: gain over Base.
    $\Delta_{\mathrm{Conso}}$: gain over NoConso.
    \textit{Dice is reported as mean $\pm$ patient-level
    95\% CI, and gains as mean $\pm$ paired
    patient-level 95\% CI in percentage points.}}
    
    \label{tab:capacity}
    \resizebox{\columnwidth}{!}{
    \begin{tabular}{lccccccc}
        \multirow{2}{*}{Methods} & \multirow{2}{*}{Enc.} & \multirow{2}{*}{\(d\)} & Params & FLOPs & Dice & $\Delta_{\mathrm{Base}}$ & $\Delta_{\mathrm{Conso}}$\\
        & & & (M) & (G) & (\%) & (pp) & (pp)\\
        \cmidrule[0.5pt]{1-8}
        Base-T & 96 & 32 & 0.39 & 9.33 & 87.49$\scriptstyle{\pm 1.73}$ &  & \\
        NoConso-T & 96 & 32 & 0.42 & 11.13 & \textcolor{blue}{\textbf{87.51}$\scriptstyle{\pm 1.70}$} &\textcolor{blue}{+0.02$\scriptstyle{\pm 0.10}$} &  \\
        \cellcolor{tong}MemoryPSI-T & \cellcolor{tong}96 & \cellcolor{tong}32 & \cellcolor{tong}0.42 & \cellcolor{tong}11.13 & \cellcolor{tong}\textcolor{pinkbold}{\textbf{87.57}$\scriptstyle{\pm 1.74}$} & \cellcolor{tong}\textcolor{pinkbold}{+0.08$\scriptstyle{\pm 0.13}$} & \cellcolor{tong}\textcolor{pinkbold}{+0.06$\scriptstyle{\pm 0.11}$}\\
        \midrule
        Base-S & 144 & 48 & 0.86 & 18.20 & 88.94$\scriptstyle{\pm 1.54}$ &  & \\
        NoConso-S & 144 & 48 & 0.93 & 21.78 & \textcolor{blue}{\textbf{89.46}$\scriptstyle{\pm 1.51}$} & \textcolor{blue}{+0.52$\scriptstyle{\pm 0.16}$} & \\
        \cellcolor{tong}MemoryPSI-S & \cellcolor{tong}144 & \cellcolor{tong}48 & \cellcolor{tong}0.93 & \cellcolor{tong}21.78 & \cellcolor{tong}\textcolor{pinkbold}{\textbf{89.60}$\scriptstyle{\pm 1.55}$} & \cellcolor{tong}\textcolor{pinkbold}{+0.66$\scriptstyle{\pm 0.18}$} & \cellcolor{tong}\textcolor{pinkbold}{+0.14$\scriptstyle{\pm 0.15}$}\\
        \midrule
        Base-B & 192 & 64 & 1.51 & 29.86 & 89.50$\scriptstyle{\pm 1.45}$ &  & \\
        NoConso-B & 192 & 64 & 1.64 & 35.82 & \textcolor{blue}{\textbf{89.71}$\scriptstyle{\pm 1.44}$} & \textcolor{blue}{+0.21$\scriptstyle{\pm 0.15}$} & \\
        \cellcolor{tong}MemoryPSI-B & \cellcolor{tong}192 & \cellcolor{tong}64 & \cellcolor{tong}1.64 & \cellcolor{tong}35.82 & \cellcolor{tong}\textcolor{pinkbold}{\textbf{90.30}$\scriptstyle{\pm 1.47}$} & \cellcolor{tong}\textcolor{pinkbold}{+0.80$\scriptstyle{\pm 0.22}$} & \cellcolor{tong}\textcolor{pinkbold}{+0.59$\scriptstyle{\pm 0.20}$}\\
        \midrule
        Base-L & 240 & 80 & 2.35 & 44.32 & 89.91$\scriptstyle{\pm 1.44}$ & & \\
        NoConso-L & 240 & 80 & 2.54 & 53.25 & \textcolor{blue}{\textbf{90.32}$\scriptstyle{\pm 1.42}$} &\textcolor{blue}{+0.41$\scriptstyle{\pm 0.17}$} & \\
        \cellcolor{tong}MemoryPSI-L & \cellcolor{tong}240 & \cellcolor{tong}80 & \cellcolor{tong}2.54 & \cellcolor{tong}53.25 & \cellcolor{tong}\textcolor{pinkbold}{\textbf{91.32}$\scriptstyle{\pm 1.37}$} & \cellcolor{tong}\textcolor{pinkbold}{+1.41$\scriptstyle{\pm 0.21}$} & \cellcolor{tong}\textcolor{pinkbold}{+1.00$\scriptstyle{\pm 0.19}$}\\
    \end{tabular}}
\end{table}

\begin{table}[t]
    \centering
    \setlength{\tabcolsep}{3.0pt}
    \renewcommand{\arraystretch}{1.05}
    \captionsetup{aboveskip=2pt}
    \caption{Encoder and latent width on BraTS2023.
    $\Delta_{\mathrm{Int}}$ and
    $\Delta_{\mathrm{Conso}}$ follow
    Eq.~\ref{eq:memory_gain}.
    Dice (\%) and paired gains follow the reporting
    conventions of Table~\ref{tab:capacity}.}

    \label{tab:caps}
    \resizebox{\columnwidth}{!}{
    \begin{tabular}{ccccccc}
        Encoder & $d$ &
        Base & NoConso & MemoryPSI &
        $\Delta_{\mathrm{Int}}$ & $\Delta_{\mathrm{Conso}}$ \\
        \midrule
        \cellcolor{tong}S & \cellcolor{tong}48 & \cellcolor{tong}88.94$\scriptstyle{\pm 1.54}$ & \cellcolor{tong}\textcolor{blue}{\textbf{89.46}$\scriptstyle{\pm 1.51}$} & \cellcolor{tong}\textcolor{pinkbold}{\textbf{89.60}$\scriptstyle{\pm 1.55}$}
          & \cellcolor{tong}+0.52$\scriptstyle{\pm 0.16}$ & \cellcolor{tong}+0.14$\scriptstyle{\pm 0.15}$ \\
          
        S & 64 & 89.02$\scriptstyle{\pm 1.57}$ & 89.48$\scriptstyle{\pm 1.55}$ & 89.69$\scriptstyle{\pm 1.52}$
          & +0.46$\scriptstyle{\pm 0.15}$ & +0.21$\scriptstyle{\pm 0.14}$ \\
        \midrule
        B & 48 & 89.39$\scriptstyle{\pm 1.47}$ & 89.67$\scriptstyle{\pm 1.44}$ & 90.00$\scriptstyle{\pm 1.48}$
          & +0.28$\scriptstyle{\pm 0.14}$ & +0.33$\scriptstyle{\pm 0.17}$ \\
          
        \cellcolor{tong}B & \cellcolor{tong}64 & \cellcolor{tong}89.50$\scriptstyle{\pm 1.45}$ & \cellcolor{tong}\textcolor{blue}{\textbf{89.71}$\scriptstyle{\pm 1.44}$} & \cellcolor{tong}\textcolor{pinkbold}{\textbf{90.30}$\scriptstyle{\pm 1.47}$}
          & \cellcolor{tong}+0.21$\scriptstyle{\pm 0.15}$ & \cellcolor{tong}+0.59$\scriptstyle{\pm 0.20}$ \\
    \end{tabular}}
\end{table}

\begin{table*}[t]
\centering
\captionsetup{aboveskip=2pt}
\caption{(a) Mean correction gain by region. (b) Mean prior-evidence discrepancy by region. (c) WT Dice/$\Delta$Dice (\%/pp) by lesion size.}
\label{tab:mechanism}
\setlength{\tabcolsep}{2.3pt}
\renewcommand{\arraystretch}{1.10}
\resizebox{\textwidth}{!}{
\begin{tabular}{@{}ccc@{}}
\begin{minipage}[t]{0.28\textwidth}
\centering
\textbf{(a)}
\begin{tabular}{lcc}
\textbf{Region} & $\bar{\mathbf{G}}_3$ & $\bar{\mathbf{G}}_4$ \\ \cmidrule[0.5pt]{1-3}
\cellcolor{tong}Boundary  & \cellcolor{tong}0.3469 & \cellcolor{tong}0.3245 \\
\cellcolor{tong}Interior  & \cellcolor{tong}0.3230 & \cellcolor{tong}0.3014\\
\end{tabular}
\end{minipage}
&
\begin{minipage}[t]{0.35\textwidth}
\centering
\textbf{(b)}
\begin{tabular}{lcc}
\textbf{Region} & $\overline{|\boldsymbol{\Delta}_3|}$ & $\overline{|\boldsymbol{\Delta}_4|}$ \\
\cmidrule[0.5pt]{1-3}
\cellcolor{tong}Correct interior  & \cellcolor{tong}1.08 & \cellcolor{tong}0.74 \\
\cellcolor{tong}Boundary  & \cellcolor{tong}1.19 & \cellcolor{tong}0.85 \\
\cellcolor{tong}Error  & \cellcolor{tong}1.29 & \cellcolor{tong}0.96 \\
\end{tabular}
\end{minipage}
&
\begin{minipage}[t]{0.35\textwidth}
\centering
\textbf{(c)}
\begin{tabular}{lccc}
\textbf{Size} &  \textbf{Base}  & \textbf{MemoryPSI} & \textbf{$\Delta \text{Dice}$} \\
\cmidrule[0.5pt]{1-4}
\cellcolor{tong}Small  & \cellcolor{tong}87.33 & \cellcolor{tong}87.45 & \cellcolor{tong}+0.12 \\
\cellcolor{tong}Medium  & \cellcolor{tong}92.68 & \cellcolor{tong}93.02 & \cellcolor{tong}+0.34 \\
\cellcolor{tong}Large  & \cellcolor{tong}93.46 & \cellcolor{tong}94.01 & \cellcolor{tong}+0.55 \\
\end{tabular}
\end{minipage}
\end{tabular}
}
\end{table*}

\noindent\textbf{Interaction versus consolidation.}
We examine how the benefit of persistent information varies with model capacity, separating fixed-state interaction from training-time consolidation. To test this, we train three matched variants at each of the four scales: Base retains the evidence and
decoding pathways; NoConso adds PSF, evidence-conditioned
retrieval, SG, and BSI while keeping the randomly
initialized persistent state fixed; and Full MemoryPSI
enables CCS during training. The overall gain then splits into two parts,

\begin{equation}
\small
\begin{aligned}
\Delta_{\mathrm{Full}}^{(s)}
&= \mathrm{Dice}_{\mathrm{Full}}^{(s)}
 - \mathrm{Dice}_{\mathrm{Base}}^{(s)} \\
&= \underbrace{
\mathrm{Dice}_{\mathrm{NoConso}}^{(s)}
-\mathrm{Dice}_{\mathrm{Base}}^{(s)}
}_{\Delta_{\mathrm{Int}}^{(s)}}
+\underbrace{
\mathrm{Dice}_{\mathrm{Full}}^{(s)}
-\mathrm{Dice}_{\mathrm{NoConso}}^{(s)}
}_{\Delta_{\mathrm{Conso}}^{(s)}},
\end{aligned}
\label{eq:memory_gain}
\end{equation}
where the former reflects interaction with a fixed state and the latter the added value of consolidation under an identical trainable architecture.

Table~\ref{tab:capacity} shows that the total
gain over the evidence-only Base increases
across the four evaluated scales, rather than
being confined to smaller models.
Fixed-state interaction peaks at the small
scale and varies nonmonotonically, whereas
consolidation gains grow with capacity and
account for most of the improvement at the
base and large scales. 
Notably, the paired patient-level consolidation gains reach $+0.59\pm0.20$ and $+1.00\pm0.19$ pp at Base and Large, respectively (95\% CIs).
Across three matched training seeds, the gains are $+0.60\pm0.02$ and $+1.01\pm0.04$ pp (mean $\pm$ SD across seeds; details: \textit{Supplementary Sec.~\ref{sec:supp_ablation_robustness}}).

\noindent\textbf{Persistent state versus wider backbone.}
A natural alternative to adding a persistent state
is to allocate additional capacity to a wider
backbone.
Fig.~\ref{fig:vis2} compares these choices:
the left and middle panels illustrate the
capacity-dependent trends, while the right
panel compares MemoryPSI and evidence-only
Base models in terms of Dice and parameter count.
MemoryPSI-S and MemoryPSI-B outperform the
wider Base-B and Base-L, respectively, in
mean Dice while requiring fewer parameters
and FLOPs. These comparisons suggest a favorable
accuracy--efficiency trade-off from persistent
state reuse relative to backbone widening
within the evaluated configurations.

\noindent\textbf{Encoder and latent capacity.}
\ Model scale changes the encoder and latent width
together, so we further evaluate a $2\times2$
configuration grid that varies them separately.
Table~\ref{tab:caps} shows that the observed
consolidation gain increases with both encoder
and latent width, while the fixed-state
interaction gain decreases slightly as the
latent width grows.
Together with the scaling study, these results
support a complementary role for persistent
information and parametric capacity within
the evaluated model family.

\subsection{Mechanism of Prior-State Integration}
\label{sec:mechanism}

\noindent\textbf{Where the prior acts.}
We then study where the persistent state influences the features and which cases benefit.
For levels 3 and 4, we average the correction gain
$\mathbf{G}_l$ and the discrepancy magnitude
$|\boldsymbol{\Delta}_l|$ over latent channels, aggregate them over diagnostic regions, and stratify cases by WT volume. Table~\ref{tab:mechanism} shows that the gain is consistently higher at tumor boundaries than in interiors at both levels, so the model admits more prior information where structure is ambiguous. The discrepancy is smallest in correctly segmented interiors and largest in erroneous regions, so larger prior--evidence disagreement is associated with segmentation errors. This is consistent with attenuating state updates under high disagreement through the batch-level factor $1-\widetilde{R}$. MemoryPSI improves Dice for small, medium, and large lesions alike, and the gain increases with tumor size.

\begin{figure}[t]
\centering
\includegraphics[width=\columnwidth]{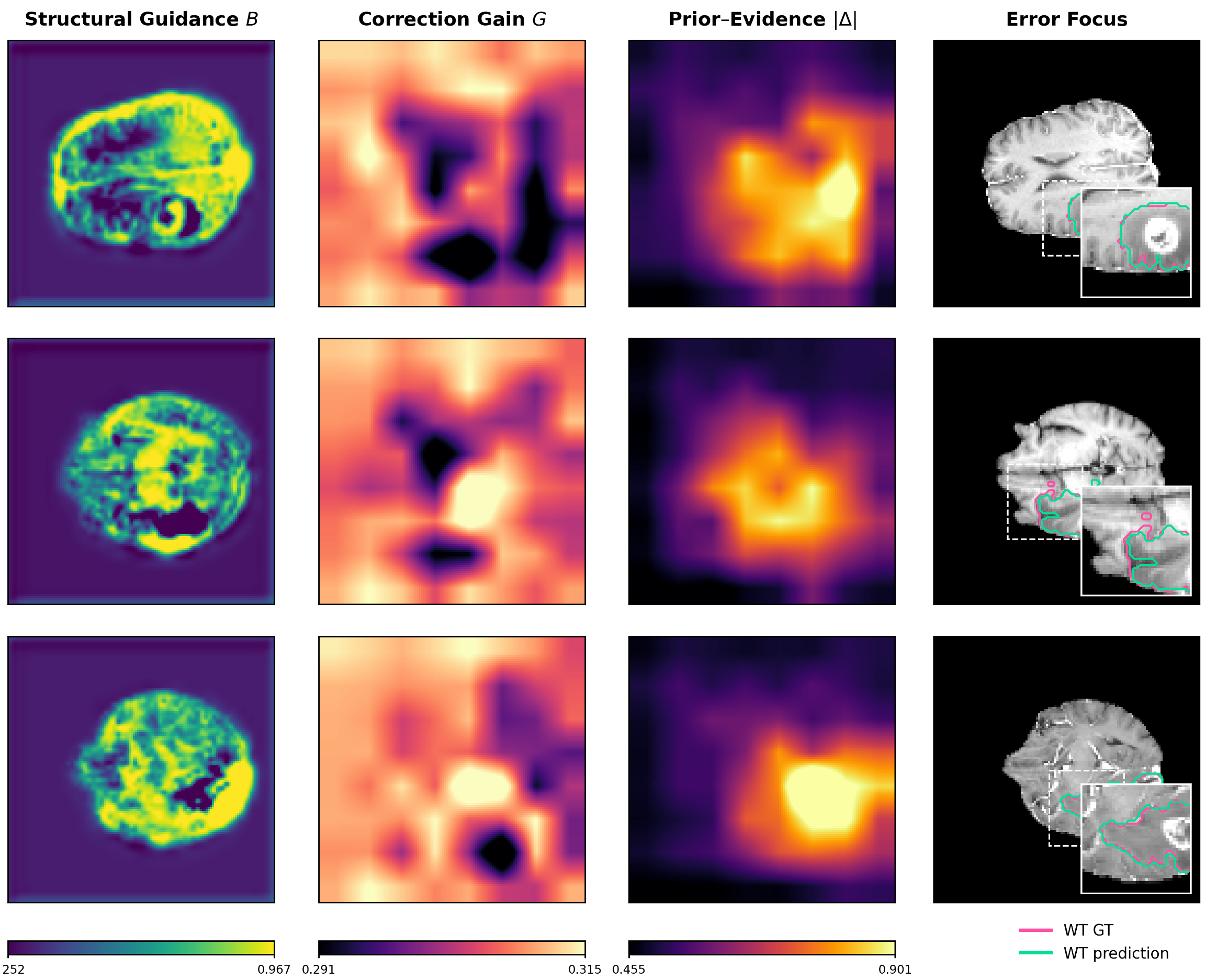}
\captionsetup{aboveskip=2pt}
\caption{\textbf{Visualization on BraTS2023.} Structural guidance $\mathbf{B}$, level-4 correction gain $\mathbf{G}_4$, discrepancy magnitude $|\boldsymbol{\Delta}_4|$, and segmentation on T1c MRI for three cases of increasing WT volume.}
\label{fig:finvis}
\end{figure}

\noindent\textbf{Visualization and state intervention.}
\ Fig.~\ref{fig:finvis} shows structural guidance responding to brain and lesion regions, spatially varying correction gains, and prior--evidence discrepancies concentrated near tumors. With network parameters fixed, matched-random state replacement lowers Base/Large Dice from 90.30/91.32 to 89.71/90.35; mean-state replacement yields 89.98/90.72.
Both interventions increase HD95, supporting the inference-time utility of the maintained state contents.
Further results and mechanism protocols are provided in \textit{Supplementary Secs.~\ref{sec:supp_state_intervention} and ~\ref{sec:supp_mechanism_vis}.}

\section{Conclusion}
\label{sec:conclusion}

We presented MemoryPSI, which complements compact 3D segmentation architectures with a fixed-size persistent structural state.
Reliability-aware training-time consolidation and evidence-conditioned bounded correction enable patient-adaptive reuse with the state frozen at inference. Across four datasets, MemoryPSI achieves state-of-the-art accuracy among lightweight models with low computational and memory costs.
Controlled scaling studies show increasing consolidation gains across the evaluated capacities, supporting information allocation as a complementary design dimension alongside architectural compression.



{
  \small
  \bibliographystyle{ieeenat_fullname}
  \bibliography{cvpr2027}
}

\clearpage
\renewcommand{\thesection}{\Alph{section}}
\renewcommand{\thesubsection}{\thesection.\arabic{subsection}}
\renewcommand{\thesubsubsection}{\thesubsection.\arabic{subsubsection}}

\section{More Implementation Details}
\label{sec:supp_impl}
\addtocontents{toc}{\protect\setcounter{tocdepth}{2}}

\subsection{Training and Model Details}
\label{sec:supp_training_group}

\subsubsection{Training Configurations}
\label{sec:supp_training_config}

\noindent\textbf{Reference Training.}
For BraTS2023, MemoryPSI is trained using AdamW
for 300 epochs with batch size 2, an initial learning
rate of $10^{-4}$, and weight decay of $10^{-5}$.
Cosine annealing reduces the learning rate to
$10^{-6}$, with automatic mixed precision enabled.
Training augmentation includes random 3D rotations
($\pm10^\circ$), flipping, scaling ($[0.95,1.05]$),
Gaussian noise ($\sigma=0.01$), and gamma-based
contrast adjustment ($[0.8,1.2]$).

\noindent\textbf{Cross-Dataset Training.}
The remaining datasets follow dataset-specific training budgets while retaining AdamW optimization and cosine learning-rate scheduling. BraTS2019 employs five-fold cross-validation with up to 200 epochs per fold, a batch size of 1, an initial learning rate of $10^{-4}$, and a weight decay of $10^{-6}$, using the same data augmentation as BraTS2023. Both ACDC and ImageCAS are trained using AdamW for 100 epochs with a batch size of 1, an initial learning rate of $10^{-3}$, and a weight decay of $10^{-2}$. Lightweight spatial augmentation is applied through random flips along the three spatial axes. For the training/validation/evaluation (TVE) experiments, checkpoint selection is based on the minimum validation loss, followed
by independent held-out evaluation.

\subsubsection{Reference Model Configuration}
\label{sec:supp_model_config}

MemoryPSI-B serves as the reference configuration
for the main BraTS2023 experiments and controlled
ablations. Its architectural and persistent-state
settings are summarized in Table~\ref{tab:supp_config}.
The corresponding network operations and persistent-state
construction are specified in Supplementary
Sec.~\ref{sec:supp_architecture}.

\subsubsection{Capacity Configurations and Controls}
\label{sec:supp_capacity}

The main-paper capacity study considers four scales: Tiny (T), Small (S),
Base (B), and Large (L), with latent widths
$d\in\{32,48,64,80\}$ and encoder channels
$(d/2,d,2d,3d)$. The underlying MemoryPSI
mechanisms, persistent-state organization,
and update rules remain unchanged across scales.

Each scale includes three controlled configurations:

\noindent\textbf{Base.}
The evidence-only network without persistent-state
retrieval or correction.

\noindent\textbf{NoConso.}
The model retains the persistent structural state,
evidence-conditioned retrieval, structural guidance,
and bounded correction, while keeping the randomly
initialized state fixed throughout training.

\noindent\textbf{Full MemoryPSI.}
The complete model with Reliability-Aware State
Consolidation (CCS) enabled during training.

NoConso and Full MemoryPSI share identical
trainable architectures and nominal inference
complexity, isolating the effect of consolidation.
Base--Full comparisons additionally reflect the
parameters and computational overhead introduced
by the persistent-state pathway.
All configurations within each scale follow
matched training and evaluation protocols.

\begin{table}[t]
    \centering
    \setlength{\tabcolsep}{5.0pt}
    \renewcommand{\arraystretch}{1.08}
    \caption{Reference configuration of MemoryPSI-B.}
    \label{tab:supp_config}
    \resizebox{\columnwidth}{!}{
    \begin{tabular}{l|c}
        Setting & Value \\
        \midrule
        Input size & $128\times128\times128$ \\
        Encoder channels & $(32,64,128,192)$ \\
        Shared latent width $d$ & 64 \\
        Persistent levels & $\{3,4\}$ \\
        State types per level & 2 \\
        Slots per state type $K$ & 4 \\
        Persistent state storage & 4 KiB (FP32) \\
        Correction cap $c$ & 0.65 \\
        Maximum consolidation rate $\alpha_0$ & 0.02 \\
    \end{tabular}}
\end{table}

\subsection{Persistent-State Maintenance and Optimization}
\label{sec:supp_maintenance_group}

\subsubsection{State Initialization and Persistence}
\label{sec:supp_state}

Persistent states are initialized from
$\mathcal{N}(0,0.02^2)$ and registered as
non-gradient buffers. Each semantic level
$l\in\{3,4\}$ maintains two state groups:
shape-oriented and structure-emphasized states.

For $K=4$ slots per group and latent width
$d=64$, the reference MemoryPSI-B stores
\begin{equation}
N_{\mathrm{state}}
=2\times2\times4\times64=1024
\end{equation}
FP32 values, requiring only 4 KiB of raw
persistent-state storage. This excludes trainable
modules and intermediate activations.

During inference, the stored states remain fixed,
while evidence-conditioned retrieval and bounded
correction remain active. No test-time labels
or online state updates are required.

\subsubsection{Training-Time State Update}
\label{sec:supp_update}

MemoryPSI separates gradient-based parameter optimization
from non-gradient persistent-state maintenance.
At each training forward pass, the level-3 and level-4
retrieval modules read detached copies of the
\emph{pre-update} persistent buffers. The retrieved priors
are integrated with current semantic features to produce
$\widehat{\mathbf Z}_3$ and $\widehat{\mathbf Z}_4$;
these corrected states contribute to both the segmentation
logits and the subsequent consolidation candidates.

After computing the logits, one batch-level update rate
is determined from normalized predictive entropy and
\emph{pre-correction} prior--evidence innovation, as
specified in the main-paper Method. The state candidates
are detached, and the buffer update runs under
\texttt{no\_grad} before the optimizer updates the trainable
parameters. Segmentation gradients still optimize the
active evidence, retrieval, guidance, correction, and
decoding pathways; they do not pass through the state write.
The exact pooling and token-selection operations are given
in Supplementary Sec.~\ref{sec:supp_architecture}.

For the NoConso control, state updates are disabled but
retrieval and correction remain active. During validation
and inference, consolidation is disabled for every variant;
state buffers are read-only and retain the values stored in
the selected checkpoint. Thus test-case order does not
change the model's persistent state.

\subsubsection{Segmentation Objective}
\label{sec:supp_loss}

For BraTS2023, we employ a class-weighted
cross-entropy and Dice objective:
\begin{equation}
\mathcal{L}_{\mathrm{seg}}
=
0.3\,\mathcal{L}_{\mathrm{WCE}}
+
0.7\,\mathcal{L}_{\mathrm{WDice}},
\end{equation}
with class weights
$\mathbf{w}^{\mathrm{ce}}=(1,3,2,5)$ and
$\mathbf{w}^{\mathrm d}=(1,2,3,5)$,
including background. The weighted Dice loss is
\begin{equation}
\mathcal{L}_{\mathrm{WDice}}
=
\frac{
\sum_{c=0}^{C-1} w^{\mathrm d}_c
\left(
1-
\frac{
2\sum_v p_{v,c}y_{v,c}+\epsilon
}{
\sum_v p_{v,c}+\sum_v y_{v,c}+\epsilon
}
\right)
}{
\sum_{c=0}^{C-1}w^{\mathrm d}_c
}.
\end{equation}
Here, $p_{v,c}$ and $y_{v,c}$ denote the predicted
probability and ground-truth indicator for class $c$
at voxel $v$. The compound objective is retained
with dataset-specific weights for ACDC $(1,3,3,2)$
and binary ImageCAS $(1,3)$, respectively.
BraTS2019 follows its fold-specific weighted Dice and
cross-entropy training objective.

\section{Detailed Model Architecture}
\addtocontents{toc}{\protect\setcounter{tocdepth}{1}}
\label{sec:supp_architecture}
This section specifies the implemented architecture underlying the main-paper Method. The mathematical properties of bounded correction and reliability-aware consolidation are established in the main paper; we focus here on network operations, persistent-state organization, and state construction.

\subsection{Compact Evidence Stream}
The four encoder stages use channels
$(d/2,d,2d,3d)$, with latent widths
$d\in\{32,48,64,80\}$ for Tiny, Small, Base, and Large,
respectively. The corresponding channel configurations are
$(16,32,64,96)$, $(24,48,96,144)$, $(32,64,128,192)$,
and $(40,80,160,240)$.
Each stage begins with a stride-two $3\times3\times3$
convolution, GroupNorm (GN), and GELU, followed by two
\emph{EvidenceBlock3D} residual blocks. For block $j$ at stage $s$,
\begin{equation}
\begin{aligned}
H_s^{(j)}
  &=\operatorname{GN}\!\left(
    \operatorname{DWConv}_{3\times3\times3}(E_s^{(j-1)})\right),\\
R_s^{(j)}
  &=\operatorname{GN}\!\left(
    \operatorname{PW}_{2}\!\left(
    \operatorname{GELU}(\operatorname{PW}_{1}(H_s^{(j)}))\right)\right),\\
E_s^{(j)}
  &=E_s^{(j-1)}+\gamma_s^{(j)}\odot R_s^{(j)}.
\end{aligned}
\label{eq:supp_b_evidence}
\end{equation}
The first pointwise projection expands the channels from $C_s$
to $2C_s$, and the second restores $C_s$. The channel-wise
residual scale $\gamma_s^{(j)}$ is initialized to $10^{-3}$.
GroupNorm uses the largest divisor of the channel count among
$\{8,4,2,1\}$. Convolutions use symmetric padding, and
trilinear resizing uses \texttt{align\_corners=False}.

\subsection{Latent-State and Final Decoders}
Independent $1\times1\times1$ projections form the shared-width
laterals $L_s=\psi_s(E_s)$. The initial top-down decoder computes
\begin{equation}
\begin{aligned}
Z_4&=f_4(L_4),\\
Z_s&=f_s\!\left(L_s+\operatorname{Up}(Z_{s+1})\right),
  \qquad s=3,2,1,
\end{aligned}
\label{eq:supp_b_initial_decoder}
\end{equation}
where $\operatorname{Up}$ is trilinear resizing to the receiving
grid, and each $f_s$ applies depthwise $3\times3\times3$ and
pointwise convolutions, with GN and GELU. For a $128^3$ input,
the evidence resolutions are $64^3$, $32^3$, $16^3$, and $8^3$.
Only $Z_3$ and $Z_4$ undergo
\emph{Prior-State Integration (PSI)}. After
correction, the output pathway is
\begin{equation}
\begin{aligned}
D_3&=\operatorname{Post}_3\!\left(
  \widehat Z_3+\operatorname{Up}(\widehat Z_4)\right),\\
D_2&=\operatorname{Post}_2\!\left(L_2+\operatorname{Up}(D_3)\right),\\
D_1&=\operatorname{Post}_1\!\left(L_1+\operatorname{Up}(D_2)\right).
\end{aligned}
\label{eq:supp_b_final_decoder}
\end{equation}
The $\operatorname{Post}_s$ blocks use the same refinement
structure as $f_s$. An additional refinement block and a
$1\times1\times1$ classifier produce logits at the $L_1$
resolution; these are interpolated to the input grid.
The initially computed $Z_1$ and $Z_2$ are not reused in the
returned logits. Their modules remain registered and are
included in the reported parameter counts.

\subsection{Persistent Structural State Field and Retrieval}
At each level $l\in\{3,4\}$, the Persistent Structural State Field (PSF) contains shape-oriented and structure-emphasized states,
$\mathcal M_l^{\mathrm{sh}},\mathcal M_l^{\mathrm{st}}
\in\mathbb R^{K\times d}$, with $K=4$. Their concatenation
$\mathcal M_l\in\mathbb R^{2K\times d}$ is a non-gradient
registered buffer initialized from $\mathcal N(0,0.02^2)$.
Across two levels, the state stores $4Kd=16d$ FP32 scalars:
$512$, $768$, $1024$, and $1280$ for Tiny through Large
($2$, $3$, $4$, and $5$ KiB, respectively).

A pointwise convolution converts the original encoder feature
$E_l$ into spatial queries; independent linear projections
produce keys and values from the $2K$ state slots.
Attention is normalized over the slots, and an output
$1\times1\times1$ convolution, GN, and GELU reconstruct the
prior $P_l$ at the query grid. Levels 3 and 4 have independent
retrieval projections. The query--key and attention--value
products require approximately $2N_l(2K)d$ multiply--accumulate
operations, where $N_l$ is the number of query locations;
this excludes the projection and decoding costs.
During training, queries at both levels read detached clones
of the \emph{pre-update} buffers. The current batch therefore
cannot read its own newly consolidated candidates.

\subsection{Structural Guidance and Bounded Correction}
Structural Guidance (SG) concatenates $L_1$ with spatially resized
$L_2$ and applies the sequence
$1\times1\times1$ convolution $\rightarrow$ GN $\rightarrow$
GELU $\rightarrow$ depthwise $3\times3\times3$ convolution
$\rightarrow$ GN $\rightarrow$ GELU $\rightarrow$
$1\times1\times1$ convolution $\rightarrow$ sigmoid.
The resulting one-channel response $B$ is resized to each
interaction level to obtain $B_l$. It receives segmentation
gradients through the correction pathway, without an
auxiliary boundary-supervision objective.

For Bounded Correction (BSI), the gain network at
level $l$ takes the $(3d+1)$-channel concatenation
$[Z_l,P_l,P_l-Z_l,B_l]$, applies a pointwise
projection, GN, GELU, one \emph{EvidenceBlock3D}, and a final
pointwise projection followed by sigmoid. Multiplication by
$c=0.65$ yields the channel-wise, spatially varying correction
gain. Each level is corrected once, using its original evidence
query and the pre-correction semantic state. The evidence-anchored
objective and norm bounds of this correction are proved in the
main-paper Method and are not repeated here.

\subsection{State Candidates and Update Semantics}
For each corrected state $\widehat Z_l$, adaptive average
pooling produces a $2\times2\times2$ spatial lattice.
The implementation flattens this lattice in depth--height--width
order and retains its first $K=4$ cells, indexed by
$(0,0,0)$, $(0,0,1)$, $(0,1,0)$, and $(0,1,1)$.
These cells belong to the first pooled depth bin and define
deterministic, crop-relative regional summaries.
Let $\mathcal P_j$ denote the mean over cell $j$, and let
$B_{l,b}$ and $\widehat Z_{l,b}$ denote the guidance and
corrected features for batch element $b$. The two candidates are
\begin{equation}
\begin{aligned}
T_{l,j}^{\mathrm{sh}}
 &=\frac{1}{B_{\mathrm{sz}}}\sum_{b=1}^{B_{\mathrm{sz}}}
     \mathcal P_j(\widehat Z_{l,b}),\\
T_{l,j}^{\mathrm{st}}
 &=\frac{1}{B_{\mathrm{sz}}}\sum_{b=1}^{B_{\mathrm{sz}}}
   \frac{\mathcal P_j(B_{l,b}\widehat Z_{l,b})}
        {\max\{\mathcal P_j(B_{l,b}),10^{-4}\}},
  \quad j=1,\ldots,K.
\end{aligned}
\label{eq:supp_b_candidates}
\end{equation}
The shape-oriented group retains unweighted regional means;
the structure-emphasized group uses normalized guidance
weighting \emph{within each volume} before averaging over
the batch. The candidate vectors have width $d$ and preserve
the same slot indexing as the corresponding persistent buffers.

One batch-level update rate is shared by both state types and
both interaction levels. It uses normalized mean predictive
entropy and the mean absolute \emph{pre-correction} innovation,
with maximum rate $\alpha_0=0.02$, as defined in the main paper.
The candidate features and reliability signals are detached,
and buffer updates run without gradients after the logits are
computed and before parameter optimization. Validation and
inference disable consolidation; the persistent buffers are
read-only, and their checkpoint values are retained.

\noindent\textbf{Relation to prior memory and structural-prior methods.}
EMANet~\cite{li2019expectation} maintains compact bases
for iterative EM feature reconstruction, while
ProtoSeg~\cite{zhou2022prototype} uses class-specific
prototypes for segmentation.
Sim-MPNet~\cite{Tang2025SimMPNet} employs
category-oriented memory priors with dynamic updates.
Recent methods also explore selective feature memory
for 3D MRI~\cite{zhao2026selective} and
prototype retrieval with gated EMA updates in
TSPFusion~\cite{elhassan2026tspfusion}.
AIC-Net~\cite{Jeon2025AICNet} and
LightMedSeg~\cite{Tyagi2026LightMedSeg} investigate
patient-adaptive anatomical priors and learned
spatial anchors, respectively.

MemoryPSI focuses on efficient cross-patient information
reuse in lightweight 3D segmentation.
Its fixed-size, class-agnostic regional states support
spatial evidence-conditioned retrieval and
structure-guided bounded correction at two semantic
levels. Corrected features provide candidates for
non-gradient consolidation during training, while
the maintained state remains frozen at inference.
The controlled studies in Supplementary Sec.~D
distinguish fixed-state interaction from consolidation,
compare a matched trainable-token alternative,
and assess inference-time dependence on retained
state contents. Capacity analyses further characterize
these effects within the evaluated model family.

\section{Data Preparation and Evaluation Details}
\addtocontents{toc}{\protect\setcounter{tocdepth}{3}}
\label{sec:supp_eval_reporting}

\subsection{Datasets and Preprocessing}
\label{sec:supp_data}

\subsubsection{BraTS2023 and BraTS2019}
We evaluate 3D brain tumor segmentation on
BraTS2023 and BraTS2019, each providing four MRI
modalities: T1, T1ce, T2, and FLAIR.
Tumor labels are mapped to three evaluation
regions: whole tumor (WT), tumor core (TC),
and enhancing tumor (ET).
MRI modalities are independently normalized using
z-score normalization. BraTS volumes are
processed to $128\times128\times128$.
BraTS2023 adopts a patient-level 70\%/10\%/20\%
TVE split,
whereas BraTS2019 follows five-fold patient-level
cross-validation with stratification by tumor grade.

\subsubsection{ACDC and ImageCAS}
We further evaluate cardiac MRI segmentation on ACDC
and coronary CT angiography (CTA) segmentation on ImageCAS. ACDC targets the right ventricle (RV), myocardium (MYO), and left ventricle (LV). Volumes are resized in-plane to $128\times128$ and padded to a depth of 32. For ImageCAS, volumes are reoriented to RAS
and resampled to 1-mm isotropic spacing.
CTA intensities are clipped to $[-100,700]$ HU
and linearly normalized to $[0,1]$.
Foreground cropping is performed using image
intensities without test-label guidance,
followed by center cropping or padding
to $128^3$ voxels. Predictions are mapped back to the original
image grid for evaluation, with regions outside
the crop assigned to background.
Both datasets adopt a 70\%/10\%/20\%
train/validation/evaluation split, with
patient-level partitioning for ACDC and
case-level partitioning for ImageCAS.

\addtocontents{toc}{\protect\setcounter{tocdepth}{2}}

\subsection{Evaluation Protocols}
\label{sec:supp_eval}

\noindent\textbf{Segmentation Accuracy.} We report Dice and the 95th-percentile Hausdorff distance (HD95) for WT, TC, and ET on BraTS, RV, MYO, and LV on ACDC, and coronary arteries (CA) on ImageCAS. HD95 is computed from bidirectional surface distances using voxel spacing and reported in millimeters (mm) across all four datasets. BraTS is evaluated on the resized $128^3$ grid. For ACDC, predictions are resized back to the original image dimensions after removing depth padding. For ImageCAS, predictions from the cropped $128^3$ volume are mapped back to the native image grid, with regions outside the crop assigned to background.

\noindent\textbf{Statistical Analysis.} For the capacity analyses in main-paper
Tables~6 and 7, we report patient-level
95\% confidence intervals (CIs).
Average Dice is computed per patient across
WT, TC, and ET, with two-sided Student's $t$
CIs given by
$\bar{x}\pm t_{0.975,n-1}s/\sqrt{n}$,
where $n$ is the number of evaluation patients
and $s$ is the sample standard deviation.
Performance gains use the same procedure
on paired patient-wise Dice differences. 
Paired Dice and HD95 differences use the same
patient-level 95\% CI procedure, with Dice gains
in pp and HD95 reductions in mm.
Here, $\pm$ denotes CI half-widths, except for
the Mean$\pm$SD rows in Sec.~\ref{sec:supp_ablation_robustness}, which report
mean $\pm$ sample standard deviation (SD)
across training seeds.

\noindent\textbf{Test-Time Augmentation.} BraTS2023 employs three-scale test-time
augmentation (TTA) at $\{0.9,1.0,1.1\}$.
ACDC and ImageCAS adopt the same scales for in-plane
multi-scale inference, whereas BraTS2019 is evaluated without TTA.

\section{More Ablation Studies}
\label{sec:supp_ablation}
\subsection{Prior-State Interaction Studies}
\label{sec:supp_ablation_interaction}

\noindent\textbf{Correction-cap sensitivity.}
We evaluate $c\in\{0.25,0.50,0.65,0.80,1.00\}$
with other settings fixed. Table~\ref{tab:supp_gain_cap} shows that
$c=0.65$ achieves the best Dice and HD95,
favoring moderate prior correction.

\begin{table}[t]
    \centering
    \small
    \setlength{\tabcolsep}{8.0pt}
    \renewcommand{\arraystretch}{1.12}
    \caption{Sensitivity to the maximum correction gain $c$ on BraTS2023.}
    \label{tab:supp_gain_cap}
    \begin{tabular}{c|cc}
        $c$ & Avg Dice $\uparrow$ & Avg HD95 $\downarrow$ \\
\cmidrule[0.5pt]{1-3}
        0.25 & 89.87 & 2.75 \\
        0.50 & 90.21 & 2.53 \\
        \cellcolor{tong}0.65 & \cellcolor{tong}\textcolor{pinkbold}{\textbf{90.30}} & \cellcolor{tong}\textcolor{pinkbold}{\textbf{2.46}} \\
        0.80 & 90.19 & 2.51 \\
        1.00 & 90.11 & 2.55 \\

    \end{tabular}
\end{table}

\noindent\textbf{State content and interaction levels.}
Tables~\ref{tab:supp_state_content} and ~\ref{tab:supp_levels} show that combining both state types
and both semantic levels outperforms their
individual counterparts, supporting complementary
state representations and multilevel integration.

\begin{table}[t]
    \centering
    \small
    \setlength{\tabcolsep}{4.0pt}
    \renewcommand{\arraystretch}{1.12}
    \caption{Ablation of persistent-state content on BraTS2023.}
    \label{tab:supp_state_content}
    \begin{tabular}{l|cc}
        State content & Avg Dice $\uparrow$ & Avg HD95 $\downarrow$ \\
        \cmidrule[0.5pt]{1-3}
        Global/shape-oriented only & 90.04 & 2.61 \\
        Structure-emphasized only & 90.12 & 2.55 \\
        \cellcolor{tong}Both state groups & \cellcolor{tong}\textcolor{pinkbold}{\textbf{90.30}} & \cellcolor{tong}\textcolor{pinkbold}{\textbf{2.46}} \\
    \end{tabular}
\end{table}

\begin{table}[t]
    \centering
    \small
    \setlength{\tabcolsep}{12.5pt}
    \renewcommand{\arraystretch}{1.12}
    \caption{Ablation of semantic levels used for state retrieval and
    correction on BraTS2023.}
    \label{tab:supp_levels}
    \begin{tabular}{l|cc}
        State levels & Avg Dice $\uparrow$ & Avg HD95 $\downarrow$ \\
\cmidrule[0.5pt]{1-3}
        Level 3 only & 90.07 & 2.61 \\
        Level 4 only & 89.99 & 2.67 \\
        \cellcolor{tong}Levels 3 + 4 & \cellcolor{tong}\textcolor{pinkbold}{\textbf{90.30}} & \cellcolor{tong}\textcolor{pinkbold}{\textbf{2.46}} \\
    \end{tabular}
\end{table}

\noindent\textbf{Consolidation strategy.}
We compare full CCS with fixed-rate EMA and
variants using uncertainty or disagreement alone.
To isolate reliability-conditioned updates
from write-rate magnitude and variability,
we introduce two additional controls.
Let $\alpha_t^{\mathrm{Full}}$ denote the rates
recorded during Full training.
Matched-Fixed uses an epoch-wise constant
$a_e$ matching Full's cumulative state retention,
while Epoch-Shuffled permutes these rates within
each epoch, preserving their distribution but
disrupting their alignment with training batches.
Original-order replay serves as an implementation
consistency check. All variants follow matched
training and evaluation protocols.

\begin{table}[t]
    \centering
    \setlength{\tabcolsep}{1.5pt}
    \renewcommand{\arraystretch}{1.12}
    \caption{Ablation of consolidation rules
    on BraTS2023. Fixed EMA uses $\alpha_0$;
    uncertainty-aware and disagreement-aware
    variants use $\alpha_0(1-U)$ and
    $\alpha_0(1-\widetilde R)$, respectively.
    Matched-Fixed uses $a_e$, Epoch-Shuffled
    reorders Full's update rates, and CCS uses
    $\alpha_t=\alpha_0(1-U)(1-\widetilde R)$.
    $\Delta_{\mathrm{Dice}}$ denotes Full--Variant
    Dice gains (pp), while $\Delta_{\mathrm{HD95}}$
    denotes Variant--Full HD95 differences (mm).
    Values are paired patient-level means $\pm$
    95\% CI half-widths; positive differences
    favor Full.}
    \label{tab:supp_consolidation}
    \small
    \begin{tabular}{l|cccc}
        Update rule & Dice & HD95 &
        $\Delta_{\mathrm{Dice}}$ &
        $\Delta_{\mathrm{HD95}}$ \\
        \cmidrule[0.5pt]{1-5}
        Fixed EMA ($\alpha_0$)
        & 90.08 & 2.57
        & $+0.22\pm0.12$ & $+0.11\pm0.08$ \\
        Uncertainty-aware
        & 90.16 & 2.55
        & $+0.14\pm0.10$ & $+0.09\pm0.07$ \\
        Disagreement-aware
        & 90.19 & 2.49
        & $+0.11\pm0.07$ & $+0.03\pm0.04$ \\
        Matched-Fixed ($a_e$)
        & 90.14 & 2.53
        & $+0.16\pm0.11$ & $+0.07\pm0.06$ \\
        Epoch-Shuffled
        & 90.17 & 2.50
        & $+0.13\pm0.09$ & $+0.04\pm0.04$ \\
        \cellcolor{tong}CCS (Full, $\alpha_t$)
        & \cellcolor{tong}\textcolor{pinkbold}{\textbf{90.30}}
        & \cellcolor{tong}\textcolor{pinkbold}{\textbf{2.46}}
        & \cellcolor{tong}\textbf{--}
        & \cellcolor{tong}\textbf{--} \\
    \end{tabular}
\end{table}

Table~\ref{tab:supp_consolidation} shows that
full CCS achieves 90.30\% Dice and 2.46\,mm
HD95, outperforming fixed EMA by
$0.22\pm0.12$ pp and $0.11\pm0.08$\,mm,
respectively (paired patient-level 95\%
CI half-widths). Uncertainty-only and
disagreement-only updates yield intermediate
performance, supporting the joint use of
both reliability signals. Full further exceeds
Matched-Fixed by $0.16\pm0.11$ pp Dice and
reduces HD95 by $0.07\pm0.06$\,mm.
Against Epoch-Shuffled, the corresponding
improvements are $0.13\pm0.09$ pp and
$0.04\pm0.04$\,mm.
These comparisons support the value of
reliability-aligned state updates beyond
matched cumulative retention or write-rate
distributions, with more consistent evidence
in Dice than HD95.

\noindent\textbf{Sensitivity to state capacity.}
We vary the number of stored vectors per state type
and level, $K\in\{1,2,4,8\}$, using the same
$2\times2\times2$ pooling grid.

\begin{table}[t]
    \centering
    \small
    \setlength{\tabcolsep}{11.5pt}
    \renewcommand{\arraystretch}{1.12}
    \caption{Sensitivity to persistent-state capacity. Storage assumes FP32
    states at two levels and two state types.}
    \label{tab:supp_slots}
    \begin{tabular}{c|c|cc}
        $K$ & State storage & Avg Dice $\uparrow$ & Avg HD95 $\downarrow$ \\
        \cmidrule[0.5pt]{1-4}
        1 & $\sim1$ KiB & 89.79 & 2.80 \\
        2 & $\sim2$ KiB & 90.07 & 2.61 \\
        \cellcolor{tong}4 & \cellcolor{tong}$\sim4$ KiB & \cellcolor{tong}\textcolor{pinkbold}{\textbf{90.30}} & \cellcolor{tong}\textcolor{pinkbold}{\textbf{2.46}} \\
        8 & $\sim8$ KiB & 90.32 & 2.45 \\
        
    \end{tabular}
\end{table}

Table~\ref{tab:supp_slots} shows substantial improvements
from $K=1$ to $K=4$, while increasing $K$ to $8$
yields only 0.02 percentage points higher Dice and
0.01 mm lower HD95 at twice the state storage.
Thus, $K=4$ provides a favorable accuracy--storage
trade-off within the evaluated configurations.

\noindent\textbf{Encoder--Latent Capacity Decoupling.}
To disentangle the capacity factors jointly
varied in the main T/S/B/L study, we conduct
a $2\times2$ factorial experiment using
Small and Base encoders with shared latent
widths $d\in\{48,64\}$. Their encoder
channels are $(24,48,96,144)$ and
$(32,64,128,192)$, respectively.
The original S/48 and B/64 configurations
serve as references, while S/64 and B/48
complete the factorial design.

Each combination is evaluated under Base,
NoConso, and Full MemoryPSI with matched
BraTS2023 protocols. The persistent levels
$\{3,4\}$, two state types per level,
slot count $K=4$, correction cap $c=0.65$,
and maximum consolidation rate
$\alpha_0=0.02$ remain unchanged.

\noindent\textbf{Factorial Interaction.}
Let $\Delta_{\mathrm{Conso}}(E,d)$ denote
the Full--NoConso Dice gain for encoder
$E$ and latent width $d$.
The encoder--latent interaction contrast is
\begin{equation}
\begin{aligned}
\mathcal I_{\mathrm{Conso}}
={}&
[\Delta_{\mathrm{Conso}}(E_B,64)
-\Delta_{\mathrm{Conso}}(E_B,48)]\\
&-
[\Delta_{\mathrm{Conso}}(E_S,64)
-\Delta_{\mathrm{Conso}}(E_S,48)]\\
={}&(0.59-0.33)-(0.21-0.14)\\
={}&+0.19\ \mathrm{pp}.
\end{aligned}
\label{eq:supp_factorial_interaction}
\end{equation}
The positive point estimate indicates
that increasing latent width yields a
larger consolidation-gain increase under
the Base encoder than under the Small
encoder. In contrast, fixed-state
interaction gains decrease slightly
with latent width under both encoders.

These distinct responses provide further
evidence of capacity-dependent structural
information reuse. Since latent width also
affects semantic representations and
projection layers, the observed effects
cannot be attributed exclusively to
memory retrieval. The interaction contrast
characterizes the evaluated configurations
rather than establishing a general
capacity-scaling law.

\subsection{Matched-Budget Memory Comparisons}
\label{sec:supp_ttb}

To assess whether persistent-state consolidation
offers benefits beyond alternative memory designs,
we compare Full MemoryPSI with three matched-budget
controls: Trainable Token Bank (TTB), Shuffled
Regional Memory (Shuf), and Non-Spatial EMA
(NS-EMA). TTB learns state tokens through
backpropagation; Shuf disrupts cross-case regional
correspondence by permuting per-case candidate
slots before batch aggregation; and NS-EMA
constructs similarity-based non-spatial prototypes.
All variants preserve the same backbone, state
capacity, retrieval, structural guidance, and
bounded correction pathways, under matched
training and evaluation protocols.

\begin{table}[t]
\centering
\small
\caption{Matched-budget memory comparisons on
BraTS2023. TTB uses trainable tokens; Shuf
disrupts regional correspondence; NS-EMA uses
non-spatial prototypes; and Full employs regional
consolidation. $\Delta$ denotes Full--variant
Dice gains (pp), reported as mean $\pm$ paired
patient-level 95\% CI half-widths.}
\label{tab:supp_ttb}
\renewcommand{\arraystretch}{1.12}

\textit{(a) Average Dice (\%)} \\
\setlength{\tabcolsep}{11.3pt}
\begin{tabular}{l|cccc}
Scale & TTB & Shuf & NS-EMA & Full \\
\midrule
Base & 90.02 & 89.97 & 90.11 &
\cellcolor{tong}\textcolor{pinkbold}{\textbf{90.30}} \\
Large & 90.71 & 90.62 & 90.90 &
\cellcolor{tong}\textcolor{pinkbold}{\textbf{91.32}} \\
\end{tabular}

\vspace{0.6em}
\textit{(b) Paired Dice gains (pp)}\\
\setlength{\tabcolsep}{7pt}
\begin{tabular}{l|ccc}
Scale & $\Delta_{\mathrm{TTB}}$ &
$\Delta_{\mathrm{Shuf}}$ & $\Delta_{\mathrm{NS-EMA}}$ \\
\midrule
Base & $+0.28\pm0.13$ &
$+0.33\pm0.15$ & $+0.19\pm0.09$ \\
Large & $+0.61\pm0.17$ &
$+0.70\pm0.21$ & $+0.42\pm0.14$ \\
\end{tabular}
\end{table}

As shown in Table~\ref{tab:supp_ttb},
Full exceeds TTB by $0.28\pm0.13$ and
$0.61\pm0.17$ pp at Base and Large, respectively.
Compared with Shuf, the gains are $0.33\pm0.15$
and $0.70\pm0.21$ pp; against NS-EMA, they
are $0.19\pm0.09$ and $0.42\pm0.14$ pp.
These results support the benefits of
training-derived memory, stable regional
correspondence, and spatially structured
state construction. The larger gains at Large
are consistent with the capacity-dependent
consolidation benefits observed in the main paper.


\begin{table}[t]
\centering

\caption{Multi-seed robustness and
capacity interaction on BraTS2023 and ImageCAS. Dice scores (\%) of NoConso and Full MemoryPSI
across three matched training seeds.
$\Delta_{\mathrm{Conso}}$ denotes the paired
Full--NoConso Dice gain (pp).
Seed-specific gains are reported as mean
$\pm$ paired evaluation-case-level 95\% CI
half-widths. Mean$\pm$SD rows report mean
$\pm$ sample standard deviation across seeds. 
The cross-scale interaction is defined as
$I_s=\Delta_{\mathrm{Conso},L,s}
-\Delta_{\mathrm{Conso},B,s}$
and is reported as mean $\pm$ SD across seeds.
}
\label{tab:multi_seed}
\small
\setlength{\tabcolsep}{2.5pt}
\renewcommand{\arraystretch}{1.12}
\begin{minipage}{0.48\textwidth}
\centering
\textbf{\textit{(a) Robust Capacity Analysis on BraTS2023}}
\begin{tabular}{l|l|ccc}
Scale & Seed & NoConso & Full & $\Delta_{\mathrm{Conso}}$ (pp) \\
\midrule
Base & S1 & 89.71 & 90.30 & \cellcolor{tong}$+0.59\pm0.20$ \\
     & S2 & 89.66 & 90.24 & \cellcolor{tong}$+0.58\pm0.15$  \\
     & S3 & 89.74 & 90.36 & \cellcolor{tong}$+0.62\pm0.19$  \\
     & Mean$\pm$SD
     & \cellcolor{p}$89.70\pm0.04$
     & \cellcolor{p}$90.30\pm0.06$
     & \cellcolor{p}$+0.60\pm0.02$ \\
\midrule
Large & S1 & 90.32 & 91.32 & \cellcolor{tong}$+1.00\pm0.19$ \\
      & S2 & 90.30 & 91.28 & \cellcolor{tong}$+0.98\pm0.23$  \\
      & S3 & 90.39 & 91.44 & \cellcolor{tong}$+1.05\pm0.14$  \\
      & Mean$\pm$SD
      & \cellcolor{p}$90.34\pm0.05$
      & \cellcolor{p}$91.35\pm0.08$
      & \cellcolor{p}$+1.01\pm0.04$ \\
\end{tabular}
\end{minipage}
\hfill
\begin{minipage}{0.48\textwidth}
\centering
\vspace{1.0em}
\textbf{\textit{(b) Robust Capacity Analysis on ImageCAS}}
\begin{tabular}{l|l|ccc}
Scale & Seed & NoConso & Full & $\Delta_{\mathrm{Conso}}$ (pp) \\
\midrule
Base & S1 & 70.76 & 70.98 & \cellcolor{tong}$+0.22\pm0.45$ \\
     & S2 & 70.52 & 70.91 & \cellcolor{tong}$+0.39\pm0.43$  \\
     & S3 & 70.28 & 70.56 & \cellcolor{tong}$+0.28\pm0.48$  \\
     & Mean$\pm$SD
     & \cellcolor{p}$70.52\pm0.24$
     & \cellcolor{p}$70.82\pm0.23$
     & \cellcolor{p}$+0.30\pm0.09$ \\
\midrule
Large & S1 & 71.26 & 71.87 & \cellcolor{tong}$+0.61\pm0.38$ \\
      & S2 & 71.23 & 72.01 & \cellcolor{tong}$+0.78\pm0.33$  \\
      & S3 & 70.98 & 71.62 & \cellcolor{tong}$+0.64\pm0.42$  \\
      & Mean$\pm$SD
      & \cellcolor{p}$71.16\pm0.15$
      & \cellcolor{p}$71.83\pm0.20$
      & \cellcolor{p}$+0.68\pm0.09$ \\
\end{tabular}
\end{minipage}
\hfill
\begin{minipage}{0.475\textwidth}
\centering
\vspace{1.0em}
\textbf{\textit{(c) Cross-Scale Consolidation
Interaction (Large--Base)}}
\begin{tabular}{l|ccccc}
Dataset & $I_s$ & S1  & S2  & S3  & Mean$\pm$SD (pp) \\
\midrule
BraTS2023 & L minus B & $+$0.41 & $+$0.40 & $+$0.43 & \cellcolor{p}$+0.41\pm0.02$ \\
ImageCAS & L minus B & $+$0.39 & $+$0.39 & $+$0.36 & \cellcolor{p}$+0.38\pm0.02$ \\
\end{tabular}
\end{minipage}
\end{table}

\subsection{Multi-Seed Robustness Analysis}
\label{sec:supp_ablation_robustness}

Table~\ref{tab:multi_seed} evaluates Base and Large
configurations across three matched training seeds
(42, 43, and 44) on BraTS2023 and ImageCAS.
Full MemoryPSI achieves positive seed-wise mean Dice gains over NoConso across both datasets and scales. On BraTS2023, the consolidation gains are
$+0.60\pm0.02$ pp for Base and
$+1.01\pm0.04$ pp for Large.
On ImageCAS, the corresponding gains are
$+0.30\pm0.09$ and $+0.68\pm0.09$ pp,
respectively (mean $\pm$ across-seed SD).
Importantly, the Large--Base consolidation
interaction remains positive for every matched
seed, averaging $+0.41\pm0.02$ pp on BraTS2023
and $+0.38\pm0.02$ pp on ImageCAS.
These results demonstrate consistent
capacity-dependent consolidation benefits
across the evaluated seeds and datasets.

\begin{table}[t]
\centering
\small
\caption{Post-training state interventions on
BraTS2023. Dice (\%) and HD95 (mm) are evaluated
with identical network weights and evaluation settings
within each scale. Only the inference state is changed.}
\label{tab:state_intervention}
\setlength{\tabcolsep}{12.5pt}
\renewcommand{\arraystretch}{1.12}
\begin{tabular}{l|l|cc}
Scale & Inference State & Dice $\uparrow$
& HD95 $\downarrow$ \\
\midrule
Base & \cellcolor{tong}Original (Full) & \cellcolor{tong}\textcolor{pinkbold}{\textbf{90.30}} & \cellcolor{tong}\textcolor{pinkbold}{\textbf{2.46}} \\
     & Matched Random & 89.71 & 3.01 \\
     & Mean State & 89.98 & 2.65 \\
\midrule
Large & \cellcolor{tong}Original (Full) & \cellcolor{tong}\textcolor{pinkbold}{\textbf{91.32}} & \cellcolor{tong}\textcolor{pinkbold}{\textbf{2.30}} \\
      & Matched Random & 90.35 & 2.89 \\
      & Mean State & 90.72 & 2.58 \\
\end{tabular}
\end{table}

\subsection{Post-Training State Intervention Analysis}
\label{sec:supp_state_intervention}

To assess the inference-time contribution of the maintained
state, we hold all network weights fixed in trained Full
MemoryPSI models and vary only the inference state. We compare the original trained state (Original),
a statistics-matched random replacement (Matched Random),
and a mean-state replacement (Mean State).
All configurations use identical evaluation settings within each scale, with no retraining or state updates.

Table~\ref{tab:state_intervention} shows that Original
achieves the highest Dice and lowest HD95 at both scales.
Relative to Original, Matched Random reduces Dice by
0.59 and 0.97 pp for Base and Large, respectively,
while Mean State reduces Dice by 0.32 and 0.60 pp.
Both replacements also increase HD95.
The larger Dice drops in the Large configuration are
consistent with greater sensitivity to state replacement
in the evaluated models. These fixed-weight interventions support the inference-time utility of the maintained state contents, complementing the training-time consolidation comparisons in the main paper.

\section{Mechanism Visualizations and Analyses}
\label{sec:supp_mechanism_vis}
\addtocontents{toc}{\protect\setcounter{tocdepth}{1}}

This section provides the diagnostic definitions, spatial
evaluation protocol, and quantitative interpretation underlying
the mechanism analysis in the main paper. We distinguish
the magnitude of prior--evidence disagreement from the
gain that controls its contribution to feature correction.
The following analyses characterize the implemented
mechanisms without assuming that every retrieved prior
is semantically correct.

\subsection{Mechanism Diagnostics and Visualization Protocol}
\label{sec:supp_mechanism_protocol}

\noindent\textbf{Mechanism signals.}
At semantic level $l\in\{3,4\}$, let
$\mathbf{Z}_l$ denote the current latent state,
$\mathbf{P}_l$ the retrieved persistent prior,
and $\mathbf{G}_l$ the channel-wise correction gain.
The prior--evidence innovation is
$\boldsymbol{\Delta}_l=\mathbf{P}_l-\mathbf{Z}_l$.
For spatial analysis, we reduce the gain and
innovation magnitude across the $d_l$ latent
channels:
\begin{equation}
\begin{aligned}
g_l(v)
&=\frac{1}{d_l}
\sum_{c=1}^{d_l}G_l(c,v),\\
r_l(v)
&=\frac{1}{d_l}
\sum_{c=1}^{d_l}
\left|\Delta_l(c,v)\right|.
\end{aligned}
\label{eq:supp_mechanism_metrics}
\end{equation}
Here, $v$ denotes a location on the corresponding
latent grid. The bounded integration rule ensures
$0\leq g_l(v)\leq c$, with $c=0.65$.
The structural guidance map $\mathbf{B}$ is
obtained by applying a sigmoid to the output
of the learned guidance module. It represents
a learned structural response rather than an
explicitly supervised boundary probability.

\noindent\textbf{Spatial region construction.}
All diagnostic regions are constructed on the
resampled $128^3$ segmentation grid before
mapping them to the latent resolutions.
Let $M$ and $\widehat{M}$ denote the binary
ground-truth and predicted whole-tumor (WT)
masks, respectively. We first define the
foreground interior and boundary as
\begin{equation}
\begin{aligned}
\Omega_{\mathrm{int}}
&=\mathcal{E}(M),\\
\Omega_{\mathrm{bnd}}
&=M\setminus\Omega_{\mathrm{int}},
\end{aligned}
\label{eq:supp_spatial_regions}
\end{equation}
where $\mathcal{E}$ denotes one iteration of
three-dimensional binary erosion.

For innovation analysis, we further distinguish
correctly predicted interior, correctly predicted
boundary, and segmentation-error regions:
\begin{equation}
\begin{aligned}
\Omega_{\mathrm{CI}}
&=\Omega_{\mathrm{int}}\cap\widehat{M},\\
\Omega_{\mathrm{CB}}
&=\Omega_{\mathrm{bnd}}\cap\widehat{M},\\
\Omega_{\mathrm{err}}
&=M\triangle\widehat{M},
\end{aligned}
\label{eq:supp_innovation_regions}
\end{equation}
where $\triangle$ denotes symmetric difference.
Thus, $\Omega_{\mathrm{err}}$ includes both
false-positive and false-negative WT voxels.
These three innovation-analysis regions are
mutually exclusive.

The gain analysis uses
$\Omega_{\mathrm{bnd}}$ and
$\Omega_{\mathrm{int}}$, whereas the innovation
analysis uses $\Omega_{\mathrm{CI}}$,
$\Omega_{\mathrm{CB}}$, and
$\Omega_{\mathrm{err}}$. In the main-paper
innovation table, ``Boundary'' denotes
$\Omega_{\mathrm{CB}}$.

\noindent\textbf{Multiscale region aggregation.}
Directly reducing binary masks to coarse
latent grids can discard narrow structures
and small foreground interiors. We therefore
preserve fractional region occupancy using
adaptive average pooling (AAP):
\begin{equation}
w_{\Omega,l}(v)=
\operatorname{AAP}_{l}
\bigl(\mathbf{1}_{\Omega}\bigr)(v),
\label{eq:supp_roi_occupancy}
\end{equation}
where $\mathbf{1}_{\Omega}$ is the full-resolution
binary region mask and
$w_{\Omega,l}(v)\in[0,1]$ indicates the
fractional occupancy of a latent cell.

For either spatial mechanism map
$m_l\in\{g_l,r_l\}$, the region-wise
response is computed as
\begin{equation}
\overline{m}_l(\Omega)=
\frac{
\sum_v w_{\Omega,l}(v)m_l(v)
}{
\sum_v w_{\Omega,l}(v)
}.
\label{eq:supp_roi_aggregation}
\end{equation}
The regional response is first computed
within each case and then averaged equally
over cases with nonempty regions.
This procedure retains partially occupied
latent cells and avoids eliminating regions
through hard downsampling.


\noindent\textbf{Lesion-size stratification.}
To examine the effect of lesion size on prior-state
interaction, cases are stratified by ground-truth WT
foreground voxel counts on the resampled $128^3$ grid.
Let $V$ denote the ground-truth WT foreground
voxel count on the resampled $128^3$ grid. Two fixed thresholds, $q_1=10{,}000$ and
$q_2=30{,}000$, define the Small
($0<V\leq q_1$), Medium ($q_1<V\leq q_2$),
and Large ($V>q_2$) groups, containing
88, 76, and 87 cases, respectively.
The same stratification is applied to Base-B and
MemoryPSI-B for consistent comparison.

For each stratum $g$, we compare the
evidence-only Base-B and the complete
MemoryPSI-B using the corresponding
BraTS2023 WT Dice evaluation protocol.
The group-wise benefit is
\begin{equation}
\Delta\mathrm{Dice}_{g}
=
\mathrm{Dice}^{g}_{\mathrm{MemoryPSI-B}}
-
\mathrm{Dice}^{g}_{\mathrm{Base-B}}.
\label{eq:supp_size_dice}
\end{equation}
The difference is reported in percentage
points. All cases within each stratum are
evaluated using the same pair of trained
models; the strata describe lesion size,
not the Tiny/Small/Base/Large model scales.

\noindent\textbf{Mechanism visualization.}
The main-paper figure visualizes three
representative BraTS2023 cases; the first column displays the learned
structural guidance $\mathbf{B}$.
The second and third columns visualize
the channel-averaged level-4 correction
gain $g_4$ and innovation magnitude $r_4$.
These latent maps are trilinearly
interpolated to the input resolution for
visualization only; their underlying
values are not modified by this display
operation.

The fourth column presents the corresponding
T1c MRI slices, with ground-truth WT
contours in magenta and model predictions
in green. The magnified regions illustrate
local segmentation details.

All mechanism responses are extracted from
the trained Full MemoryPSI-B model in
evaluation mode using a single forward pass
without test-time augmentation. The same
display range is shared across the three
cases within each mechanism column.
For visualization, color limits are
determined by the pooled 2nd and 98th
percentiles of the displayed maps.
These limits control color rendering and
should not be interpreted as the physical
bounds of the mechanism or the region-wise
statistics in the main paper.

Importantly, gain and innovation are
different diagnostic quantities:
innovation measures the discrepancy between
retrieved priors and current representations,
whereas gain determines how strongly that
discrepancy contributes to feature correction.
Neither quantity alone establishes that
the corresponding correction improves
the segmentation prediction.

\begin{table*}[t]
\centering
\small
\renewcommand{\arraystretch}{1.1}
\captionsetup{aboveskip=5pt}
\caption{Train-Valid-Eval Mode on the \textbf{ImageCAS}
Dataset using \textit{Dice (\%)} and \textit{HD95 (mm)}
Metrics.}
\label{tab:supp_tve_cas}
\begin{tabular}{l|ccc|ccc}
\multirow{2}{*}{Methods}
& \multicolumn{3}{c|}{\underline{\textit{Dice}↑\ \textit{(\%)}}}
& \multicolumn{3}{c}{\underline{\textit{HD95}↓\ \textit{(mm)}}} \\
& Train (CA) & Valid (CA) & Eval (CA)
& Train (CA) & Valid (CA) & Eval (CA) \\
\cmidrule[0.5pt]{1-7}
3D U-Net        & 70.31 & 68.94 & 67.55 & 13.70 & 18.98 & 13.31 \\
SegResNet      & 74.60 & \textcolor{pinkbold}{\textbf{71.80}} & 70.32 & 10.50 & 15.91 & 12.65 \\
SwinUNETR      & 73.85 & 71.27 & 70.25 & 10.82 & 16.06 & 11.75 \\
SegMamba       & \textcolor{blue}{\textbf{75.03}} & \textcolor{blue}{\textbf{71.69}} & \textcolor{blue}{\textbf{70.82}} & \textcolor{blue}{\textbf{8.29}} & \textcolor{blue}{\textbf{13.78}} & \textcolor{blue}{\textbf{10.70}} \\
DINO-Med3D    & \textcolor{pinkbold}{\textbf{77.87}} & 69.96 & 68.44 & \textcolor{pinkbold}{\textbf{4.89}} & 15.81 & 14.43 \\
\cmidrule[0.5pt]{1-7}
LightM-Unet    & 66.80 & 65.31 & 63.90 & 18.19 & 22.79 & 18.01 \\
SuperLightNet & 72.44 & 69.97 & 68.99 & 10.68 & 16.13 & 11.85 \\
M4Fuse         & 72.69 & 71.28 & 69.61 & 10.62 & 14.93 & 11.64 \\
\cmidrule[0.5pt]{1-7}
\cellcolor{tong}MemoryPSI
& \cellcolor{tong}74.33
& \cellcolor{tong}\textcolor{pinkbold}{\textbf{71.80}}
& \cellcolor{tong}\textcolor{pinkbold}{\textbf{70.98}}
& \cellcolor{tong}9.43
& \cellcolor{tong}\textcolor{pinkbold}{\textbf{13.75}}
& \cellcolor{tong}\textcolor{pinkbold}{\textbf{10.47}} \\
\end{tabular}
\end{table*}

\subsection{Diagnostic interpretation}
\label{sec:supp_mechanism_interpretation}

Correction gain measures the strength of prior
integration, whereas innovation measures
prior--evidence disagreement; neither alone
establishes correction benefit. CCS uses
batch-level pre-correction disagreement,
distinct from the region-wise visualization
statistics. Lesion-size analyses compare the
same Base-B and Full MemoryPSI-B models
within fixed WT-volume strata, rather than
different model capacities. These diagnostics
characterize state utilization and complement
the theoretical properties established in
the main paper.

\section{More Results Comparison}
\label{sec:supp_additional_results}
\addtocontents{toc}{\protect\setcounter{tocdepth}{3}}
\subsection{Quantitative Comparison}
\label{sec:supp_quantitative_results}
\subsubsection{Train-Valid-Eval Mode}

Tables~\ref{tab:supp_tve_cas} --~\ref{tab:supp_tve_acdc}  
report extended TVE results for
ImageCAS, BraTS2023, and ACDC, respectively.

\subsubsection{Five-Fold Cross-Validation Results}
Tables~\ref{tab:supp_cv_dice} and~\ref{tab:supp_cv_hd95}
report the per-fold Dice and HD95 results on BraTS2019,
providing a more detailed assessment of performance
across the five folds.

\subsection{Qualitative Visual Comparisons}
\label{sec:supp_qualitative_comparisons}
\label{sec:supp_qualitative}

We provide additional qualitative comparisons to
complement the quantitative results in the main paper.
For each dataset, all methods are visualized using
identical cases, anatomical slices, and orientations,
with consistent segmentation overlays.
These comparisons illustrate differences in anatomical
localization, structural preservation, and boundary
delineation across methods. Notes: 
We use the Base-scale configurations of
M4Fuse (M4Fuse-B) and MemoryPSI (MemoryPSI-B)
for all qualitative visualizations.

\subsubsection{Visual Comparison on BraTS}
\label{sec:supp_vis_brats23}

\begin{figure*}[htbp]
    \centering
    \includegraphics[width=\textwidth]{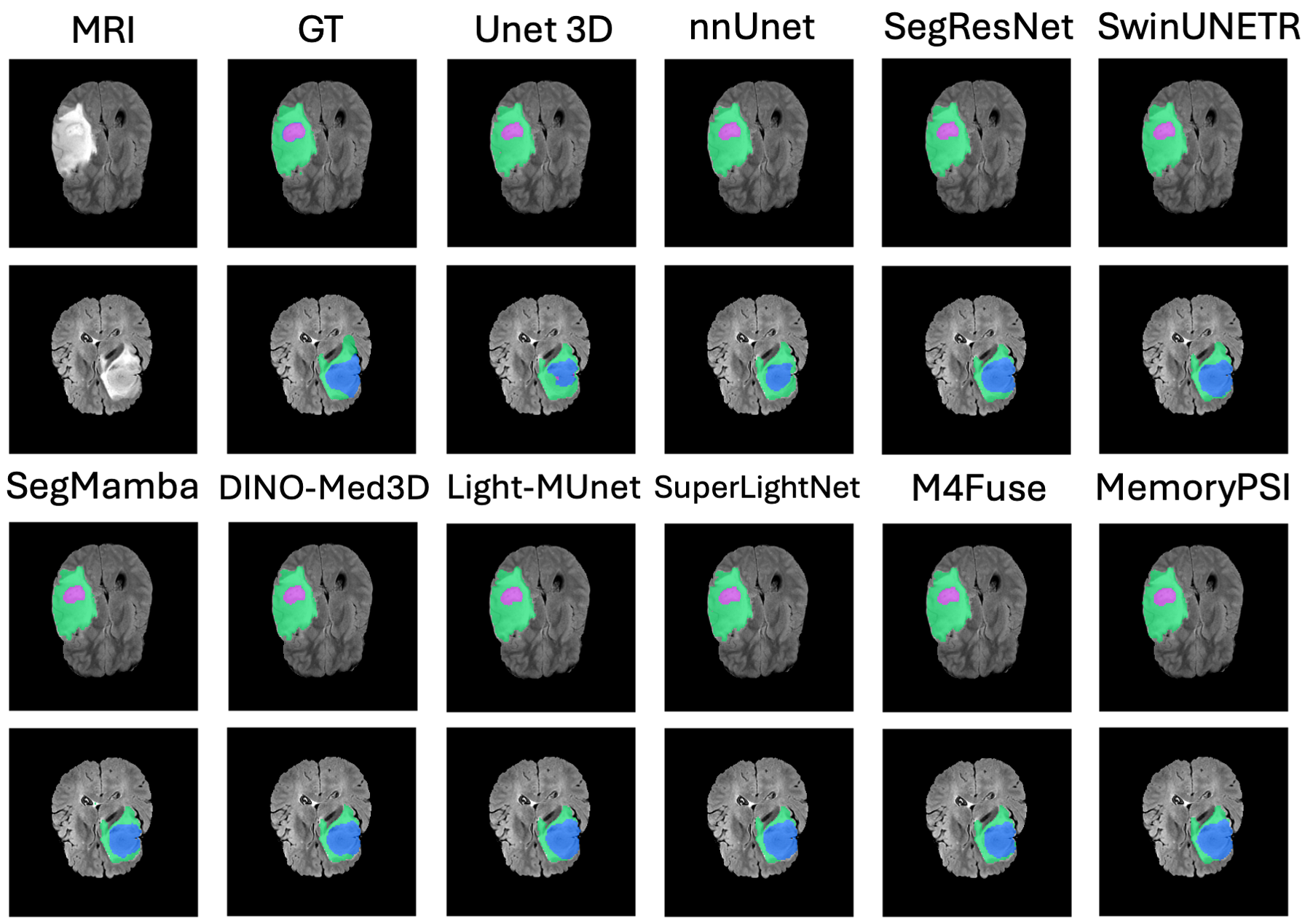}
    \caption{Extended qualitative comparison on BraTS2023.
    Predictions from different methods are compared with
    ground-truth annotations on matched MRI volumes and slices,
    using consistent colors for WT, TC, and ET regions.
    \textit{Best viewed with zoom.}}
    \label{fig:supp_brats23}
\end{figure*}

We compare brain tumor segmentation results across
different methods, focusing on whole tumor (WT),
tumor core (TC), and enhancing tumor (ET).
Predictions are visualized alongside the corresponding
MRI inputs and ground-truth annotations to highlight
differences in tumor localization, boundary delineation,
and subregion preservation. (Fig. \ref{fig:supp_brats23})

\subsubsection{Visual Comparison on ACDC}
\label{sec:supp_vis_acdc}

\begin{figure*}[htbp]
    \centering
    \includegraphics[width=\textwidth]{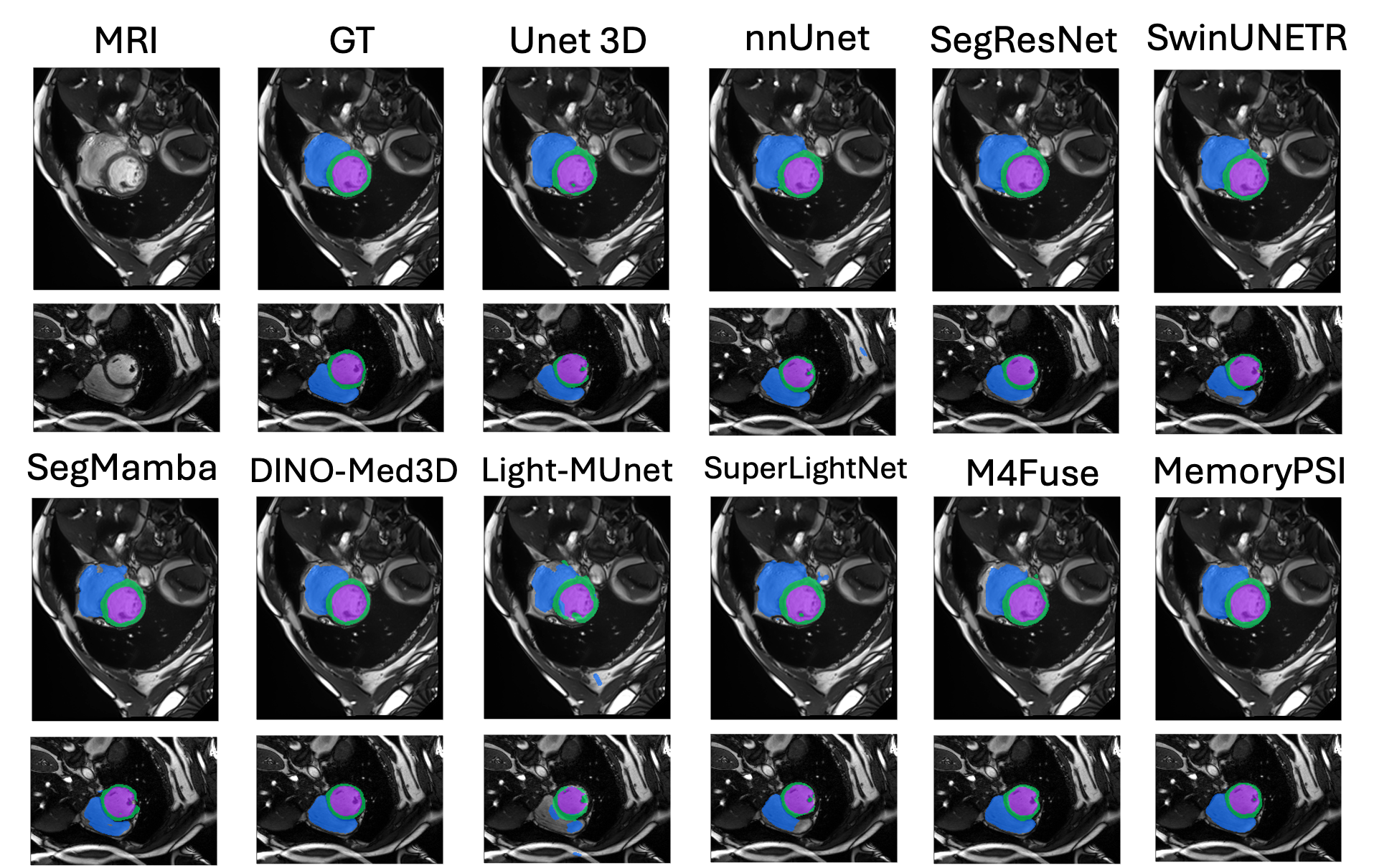}
    \caption{Qualitative comparison on ACDC. Rows show two held-out cardiac MRI cases, and columns show the original MRI, ground truth, and predictions from different methods, respectively. The RV, MYO, and LV are shown in blue, green, and purple, respectively. All methods are visualized on identical slices. \textit{Best viewed with zoom.}}
    \label{fig:supp_acdc}
\end{figure*}

We compare segmentation results for the right ventricle
(RV), myocardium (MYO), and left ventricle (LV)
on matched cardiac MRI cases and slices, using
consistent anatomical color mappings. (Fig. \ref{fig:supp_acdc})

\subsubsection{Visual Comparison on ImageCAS}
\label{sec:supp_vis_imagecas}

\begin{figure*}[htbp]
    \centering
    \includegraphics[width=\textwidth]{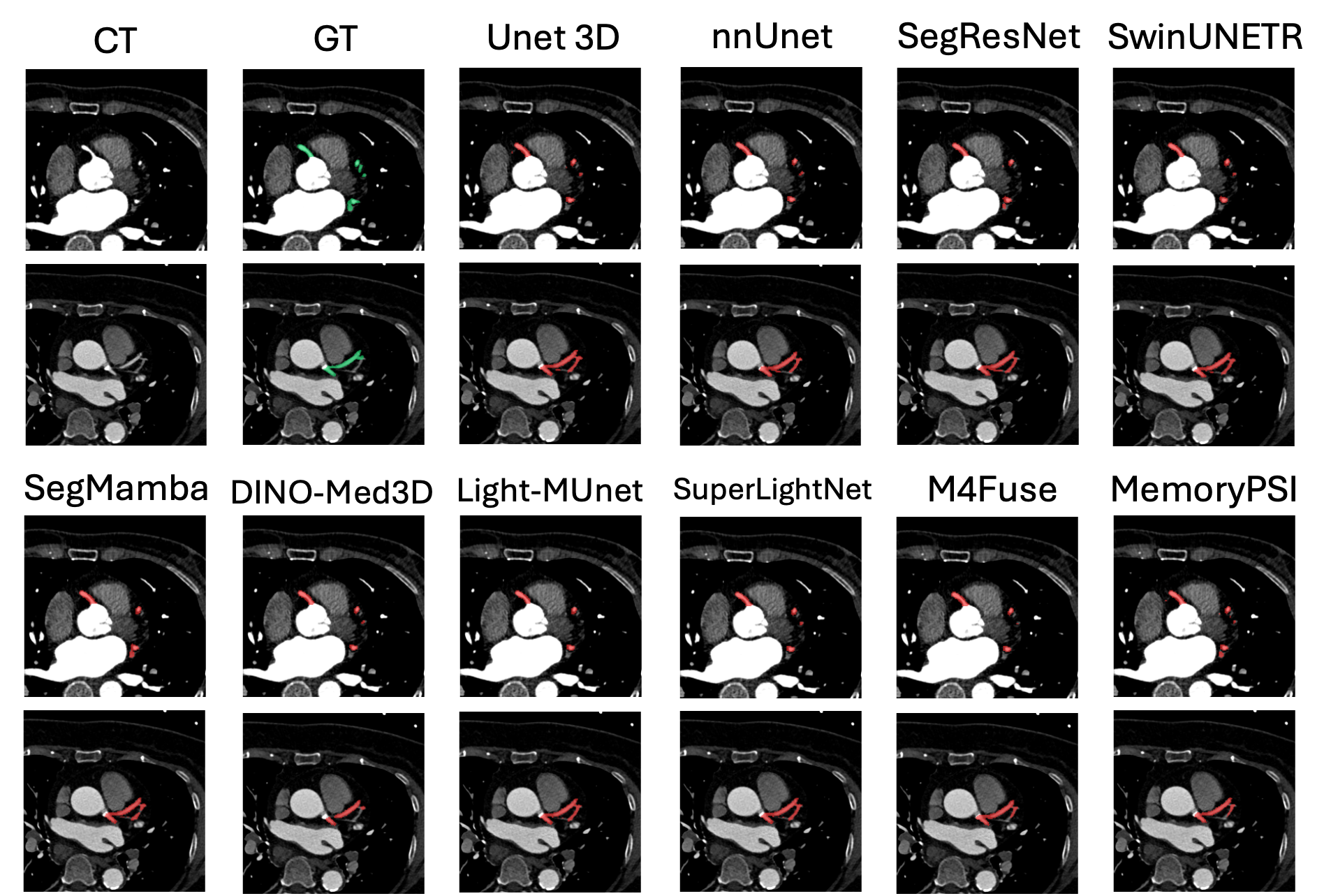}
    \caption{Qualitative comparison on ImageCAS. Rows show two held-out coronary CTA cases, and columns show the original CT, ground truth (green), and predictions from different methods (red), respectively. All methods are visualized on identical slices. \textit{Best viewed with zoom.}}
    \label{fig:supp_imagecas}
\end{figure*}

We compare coronary artery segmentation results
on two held-out coronary CTA cases.
Ground-truth annotations and model predictions
are overlaid on identical CT slices to illustrate
differences in vessel localization, fine-structure
preservation, and boundary delineation. (Fig. \ref{fig:supp_imagecas})

\section{Limitations and Future Directions}
\label{sec:supp_limitations}
\addtocontents{toc}{\protect\setcounter{tocdepth}{2}}

\noindent\textbf{Scope and limitations.}
We evaluate MemoryPSI on multiple 3D medical segmentation benchmarks.
Encoder and latent widths vary jointly across four scales, and a
factorial study examines their respective contributions. MemoryPSI
uses predefined state slots and semantic interaction levels, with
persistent representations derived from training data. The effectiveness
of bounded correction and reliability-aware consolidation under
substantial distribution shifts remains an open question.

\noindent\textbf{Future directions.}
We will study adaptive state construction, dynamic slot allocation,
and reliability-controlled state adaptation across imaging conditions.
We also aim to extend parameter--knowledge decoupling and persistent
information reuse to natural-image understanding and other vision
tasks for efficient, capacity-aware representation learning.
Extensions to self-supervised, semi-supervised, and multimodal
learning will examine how to maintain and reuse information across
tasks and learning paradigms.

\begin{table*}[htbp]
\centering
\setlength{\tabcolsep}{2.5pt}
\renewcommand{\arraystretch}{1.3} 
\captionsetup{aboveskip=5pt}
\caption{ Train-Valid-Eval Mode on the \textbf{BraTS2023} Dataset using \textit{Dice (\%)} and \textit{HD95 (mm)} Metrics.}
\label{tab:supp_tve_brats}
\resizebox{\textwidth}{!}{
\begin{tabular}{l|lllllllll|lllllllll}
Model &
  \multicolumn{3}{l}{\begin{tabular}[c]{@{}l@{}}\ \ \ \ \ \ \ \ \ \ \ \underline{Train}\\ \ WT       \ \ \ \ \ TC         \ \ \ \ \ ET\end{tabular}} &
  \multicolumn{3}{l}{\begin{tabular}[c]{@{}l@{}}\ \ \ \ \ \ \ \ \ \ \ \underline{Valid}\\ \ WT       \ \ \ \ \ TC         \ \ \ \ \ ET\end{tabular}} &
  \multicolumn{3}{l|}{\begin{tabular}[c]{@{}l@{}}\ \ \ \ \ \ \ \ \ \ \ \ \underline{Eval}\\ \ WT       \ \ \ \ \ TC         \ \ \ \ \ ET\end{tabular}} &
  \multicolumn{3}{l}{\begin{tabular}[c]{@{}l@{}}\ \ \ \ \ \ \ \ \underline{Train}\\ WT       \ \ \ TC         \ \ \ ET\end{tabular}} &
  \multicolumn{3}{l}{\begin{tabular}[c]{@{}l@{}}\ \ \ \ \ \ \ \underline{Valid}\\ WT       \ \ TC         \ \ \ ET\end{tabular}} &
  \multicolumn{3}{l}{\begin{tabular}[c]{@{}l@{}}\ \ \ \ \ \ \ \ \ \underline{Eval}\\ WT       \ \ \ TC         \ \ \ ET\end{tabular}} \\ \midrule
\multicolumn{19}{c}{\cellcolor{p}\textit{(Medical 3D Models)}}\\
3D U-Net        & 88.30 & 87.82 & 80.21 & 90.33 & 87.47 & 79.95 & 89.79 & 89.32 & 81.28 & 5.11 & 4.00 & 3.41 & 5.31 & 4.35 & 3.58 & 4.69 & 3.41 & 2.88 \\
nnUnet        & 91.08 & 91.37 & 84.10 & 92.33 & 89.76 & 83.70 & 90.83 & 89.77 & 85.60 & 3.62 & 2.47 & 2.28 & 3.80 & 3.03 & 2.67 & 3.18 & 2.62 & 2.59 \\
TransBTS        & 90.31 & 91.69 & 84.33 & 91.19 & 89.77 & 82.00 & 90.28 & 89.03 & 82.42 & 3.34 & 2.39 & 2.19 & 4.12 & 3.85 & 2.90 & 4.87 & 3.38 & 2.65 \\
SegResNet        & 90.89 & 91.59 & 83.78 & 92.07 & 91.02 & 83.22 & 91.11 & 92.48 & 85.01 & 3.45 & 2.47 & 2.23 & 3.76 & 2.61 & 2.27 & 3.60 & 2.48 & 2.55 \\
SwinUNETR        & 91.67 & 91.89 & 84.33 & \textcolor{blue}{\textbf{92.92}} & \textcolor{pinkbold}{\textbf{91.38}} & 83.78 & 90.91 & 92.32 & 85.17 & 2.89 & 2.17 & 1.98 & 3.34 & 2.58 & 2.58 & 3.82 & 2.61 & 2.37 \\
SwinUNETRV2       & 91.55 & 92.26 & 83.90 & 92.81 & 90.90 & 84.57 & 91.39 & 92.99 & 85.53 & 2.88 & 2.25 & 2.02 & 3.26 & 2.66 & 2.61 & 3.44 & 2.32 & 2.23 \\
SegMamba        & 91.78 & 92.02 & 84.61 & \textcolor{pinkbold}{\textbf{93.06}} & 91.36 & \textcolor{pinkbold}{\textbf{85.91}} & \textcolor{blue}{\textbf{91.66}} & 93.14 & 86.00 & 2.85 & 2.11 & 1.95 & 3.45 & \textcolor{blue}{\textbf{2.56}} & 2.25 & 3.27 & 2.20 & 2.18 \\
DINO-Med3D        & 92.22 & 92.87 & 84.44 & 92.74 & 91.18 & 84.11 & 91.28 & 92.87 & 85.44 & \textcolor{blue}{\textbf{2.21}} & 1.94 & 2.00 & 3.40 & 2.76 & 2.39 & 3.20 & 2.22 & 2.26 \\
\multicolumn{19}{c}{\cellcolor{p}\textit{(Medical Lightweight 3D Models)}}\\
LightM-Unet        & 90.98 & 91.74 & 84.55 & 91.45 & 90.11 & 82.02 & 89.55 & 90.21 & 83.78 & 3.09 & 2.20 & 2.03 & 3.34 & 3.00 & 2.70 & 4.66 & 3.02 & 2.69 \\
SuperLightNet        & 91.51 & 92.05 & \textcolor{blue}{\textbf{85.53}} & 92.13 & 90.20 & 83.17 & 91.36 & 92.28 & 85.56 & 3.13 & 2.29 & 2.05 & 3.62 & 2.72 & 2.44 & 3.21 & 2.24 & 2.14 \\
M4Fuse-T        & 89.62 & 88.83 & 82.09 & 90.48 & 88.55 & 80.13 & 89.46 & 89.88 & 82.24 & 5.25 & 3.60 & 3.17 & 5.32 & 4.79 & 3.51 & 4.73 & 3.19 & 2.74 \\
M4Fuse-S        & 90.15 & 89.90 & 82.38 & 91.30 & 89.69 & 81.84 & 90.20 & 92.06 & 84.45 & 4.22 & 2.70 & 2.48 & 3.44 & 3.13 & 2.13 & 4.22 & 2.57 & 2.50 \\
M4Fuse-B        & 90.26 & 90.90 & 83.53 & 91.51 & 90.25 & 84.05 & 90.91 & 92.25 & 85.23 & 4.07 & 2.66 & 2.44 & 3.97 & 3.17 & 2.22 & 3.31 & 2.58 & 2.32 \\
M4Fuse-L        & 91.95 & 92.69 & 85.12 & 92.38 & \textcolor{blue}{\textbf{91.37}} & \textcolor{blue}{\textbf{85.43}} & 91.01 & 92.92 & \textcolor{blue}{\textbf{86.78}} & 3.42 & 2.41 & 2.04 & 3.68 & 2.96 & \textcolor{blue}{\textbf{1.99}} & \textcolor{blue}{\textbf{3.08}} & 2.29 & 2.15 \\
\multicolumn{19}{c}{\cellcolor{tong}\textit{(Ours: Memory-Guided Information Reuse)}}\\
\cellcolor{tong}MemoryPSI-T         & \cellcolor{tong}91.45 & \cellcolor{tong}91.73 & \cellcolor{tong}83.49 & \cellcolor{tong}91.10 & \cellcolor{tong}88.04 & \cellcolor{tong}79.89 & \cellcolor{tong}90.30 & \cellcolor{tong}90.40 & \cellcolor{tong}82.02 & \cellcolor{tong}2.68 & \cellcolor{tong}2.25 & \cellcolor{tong}2.21 & \cellcolor{tong}3.34 & \cellcolor{tong}3.21 & \cellcolor{tong}2.82 & \cellcolor{tong}3.87 & \cellcolor{tong}2.66 & \cellcolor{tong}2.42 \\
\cellcolor{tong}MemoryPSI-S         & \cellcolor{tong}91.89 & \cellcolor{tong}92.08 & \cellcolor{tong}83.65 & \cellcolor{tong}91.71 & \cellcolor{tong}89.31 & \cellcolor{tong}81.19 & \cellcolor{tong}90.65 & \cellcolor{tong}93.37 & \cellcolor{tong}84.79 & \cellcolor{tong}2.46 & \cellcolor{tong}2.00 & \cellcolor{tong}1.94 & \cellcolor{tong}3.38 & \cellcolor{tong}2.69 & \cellcolor{tong}2.37 & \cellcolor{tong}3.95 & \cellcolor{tong}2.25 & \cellcolor{tong}2.17 \\
\cellcolor{tong}MemoryPSI-B         & \cellcolor{tong}\textcolor{blue}{\textbf{92.41}} & \cellcolor{tong}\textcolor{pinkbold}{\textbf{93.12}} & \cellcolor{tong}85.35 & \cellcolor{tong}92.47 & \cellcolor{tong}90.13 & \cellcolor{tong}82.06 & \cellcolor{tong}91.41 & \cellcolor{tong}\textcolor{blue}{\textbf{93.55}} & \cellcolor{tong}85.94 & \cellcolor{tong}2.24 & \cellcolor{tong}\textcolor{blue}{\textbf{1.83}} & \cellcolor{tong}\textcolor{blue}{\textbf{1.84}} & \cellcolor{tong}\textcolor{blue}{\textbf{2.97}} & \cellcolor{tong}2.68 & \cellcolor{tong}2.37 & \cellcolor{tong}3.17 & \cellcolor{tong}\textcolor{pinkbold}{\textbf{2.12}} & \cellcolor{tong}\textcolor{blue}{\textbf{2.10}} \\
\cellcolor{tong}MemoryPSI-L         & \cellcolor{tong}\textcolor{pinkbold}{\textbf{92.65}} & \cellcolor{tong}\textcolor{blue}{\textbf{93.10}} & \cellcolor{tong}\textcolor{pinkbold}{\textbf{85.65}} & \cellcolor{tong}92.37 & \cellcolor{tong}90.15 & \cellcolor{tong}83.32 & \cellcolor{tong}\textcolor{pinkbold}{\textbf{91.84}} & \cellcolor{tong}\textcolor{pinkbold}{\textbf{94.01}} & \cellcolor{tong}\textcolor{pinkbold}{\textbf{88.11}} & \cellcolor{tong}\textcolor{pinkbold}{\textbf{2.13}} & \cellcolor{tong}\textcolor{pinkbold}{\textbf{1.80}} & \cellcolor{tong}\textcolor{pinkbold}{\textbf{1.78}} & \cellcolor{tong}\textcolor{pinkbold}{\textbf{2.61}} & \cellcolor{tong}\textcolor{pinkbold}{\textbf{2.30}} & \cellcolor{tong}\textcolor{pinkbold}{\textbf{1.88}} & \cellcolor{tong}\textcolor{pinkbold}{\textbf{2.70}} & \cellcolor{tong}\textcolor{blue}{\textbf{2.15}} & \cellcolor{tong}\textcolor{pinkbold}{\textbf{2.06}} 
\end{tabular}
}
\end{table*}

\begin{table*}[htbp]
\centering
\setlength{\tabcolsep}{2.4pt}
\renewcommand{\arraystretch}{1.5} 
\captionsetup{aboveskip=5pt}
\caption{ Train-Valid-Eval Mode on the \textbf{ACDC} Dataset using \textit{Dice (\%)} and \textit{HD95 (mm)} Metrics.}
\label{tab:supp_tve_acdc}
\resizebox{\textwidth}{!}{
\begin{tabular}{l|lllllllll|lllllllll}
Model & \multicolumn{3}{l}{\begin{tabular}[c]{@{}l@{}}\ \ \ \ \ \ \ \ \ \ \ \underline{Train}\\ \ \ RV       \ \ \ MYO         \ \ LV\end{tabular}} &
  \multicolumn{3}{l}{\begin{tabular}[c]{@{}l@{}}\ \ \ \ \ \ \ \ \ \ \ \underline{Valid}\\ \ \ RV       \ \ \ MYO         \ \ LV\end{tabular}} &
  \multicolumn{3}{l|}{\begin{tabular}[c]{@{}l@{}}\ \ \ \ \ \ \ \ \ \ \ \underline{Eval}\\ \ \ RV       \ \ \ MYO         \ \ LV\end{tabular}} &
  \multicolumn{3}{l}{\begin{tabular}[c]{@{}l@{}}\ \ \ \ \ \ \ \ \ \ \ \underline{Train}\\ \ \ RV       \ \ \ MYO         \ \ LV\end{tabular}} &
  \multicolumn{3}{l}{\begin{tabular}[c]{@{}l@{}}\ \ \ \ \ \ \ \ \ \ \ \underline{Valid}\\ \ \ RV       \ \ \ MYO         \ \ LV\end{tabular}} &
  \multicolumn{3}{l}{\begin{tabular}[c]{@{}l@{}}\ \ \ \ \ \ \ \ \ \ \ \underline{Eval}\\ \ \ RV       \ \ \ MYO         \ \ LV\end{tabular}} \\ \cmidrule[0.5pt]{1-19}
3D U-Net         & 73.08 & 71.40 & 84.77 & 67.09 & 67.96 & 79.75 & 69.99 & 69.57 & 82.63 & 24.46 & 10.27 & 9.36 & 40.14 & 16.99 & 15.31 & 30.78 & 12.58 & 10.94 \\
SegResNet      & 81.42 & 77.23 & 87.87 & 76.77 & 74.39 & 86.05 & 74.02 & 70.16 & 85.80 & 8.00 & 5.59 & 5.99 & 12.72 & 7.30 & 12.59 & \textcolor{blue}{\textbf{15.22}} & 8.89 & \textcolor{blue}{\textbf{8.12}} \\
SwinUNETR       & 83.38 & 82.67 & 90.58 & 73.37 & 73.83 & 79.94 & 68.54 & 73.13 & 83.30 & 10.47 & 4.90 & 5.02 & 21.30 & 13.36 & 15.55 & 44.80 & 10.32 & 9.32 \\
SegMamba        & 84.57 & 81.32 & 90.73 & 77.08 & 76.85 & 82.41 & 70.16 & 73.06 & 83.93 & 9.56 & 4.65 & 4.42 & 23.07 & 8.47 & 11.28 & 26.95 & 11.99 & 11.32 \\
DINO-Med3D        & \textcolor{pinkbold}{\textbf{91.80}} & \textcolor{pinkbold}{\textbf{86.03}} & \textcolor{pinkbold}{\textbf{93.75}} & \textcolor{pinkbold}{\textbf{83.09}} & \textcolor{pinkbold}{\textbf{81.72}} & \textcolor{pinkbold}{\textbf{89.67}} & \textcolor{pinkbold}{\textbf{83.21}} & \textcolor{pinkbold}{\textbf{80.66}} & \textcolor{pinkbold}{\textbf{90.35}} & \textcolor{pinkbold}{\textbf{2.54}} & \textcolor{pinkbold}{\textbf{2.60}} & \textcolor{pinkbold}{\textbf{2.18}} & \textcolor{pinkbold}{\textbf{8.62}} & \textcolor{pinkbold}{\textbf{5.36}} & \textcolor{pinkbold}{\textbf{10.11}} & 15.74 & \textcolor{pinkbold}{\textbf{7.35}} & 10.57 \\
\cmidrule[0.5pt]{1-19}
LightM-Unet      & 61.92 & 65.45 & 78.42 & 63.41 & 64.73 & 77.33 & 50.91 & 61.35 & 75.46 & 68.54 & 28.97 & 23.20 & 59.97 & 28.34 & 19.48 & 74.44 & 25.26 & 25.74 \\
SuperLightNet   & 81.28 & 79.01 & 89.78 & 71.38 & 66.44 & 79.26 & 67.94 & 68.23 & 83.42 & 11.27 & 6.26 & 5.39 & 18.35 & 23.52 & 21.15 & 30.23 & 11.20 & 11.21 \\
M4Fuse       & 81.75 & 80.13 & 90.19 & 73.80 & 76.44 & \textcolor{blue}{\textbf{86.76}} & 71.52 & 73.42 & 84.27 & 10.39 & 5.60 & 6.54 & 22.66 & 11.13 & 11.58 & 42.69 & 13.86 & 9.55 \\
\cmidrule[0.5pt]{1-19}
\cellcolor{tong}MemoryPSI         & \cellcolor{tong}\textcolor{blue}{\textbf{85.66}} & \cellcolor{tong}\textcolor{blue}{\textbf{83.58}} & \cellcolor{tong}\textcolor{blue}{\textbf{90.87}} & \cellcolor{tong}\textcolor{blue}{\textbf{79.47}} & \cellcolor{tong}\textcolor{blue}{\textbf{78.99}} & \cellcolor{tong}86.60 & \cellcolor{tong}\textcolor{blue}{\textbf{77.20}} & \cellcolor{tong}\textcolor{blue}{\textbf{73.54}} & \cellcolor{tong}\textcolor{blue}{\textbf{86.99}} & \cellcolor{tong}\textcolor{blue}{\textbf{7.06}} & \cellcolor{tong}\textcolor{blue}{\textbf{4.28}} & \cellcolor{tong}\textcolor{blue}{\textbf{4.16}} & \cellcolor{tong}\textcolor{blue}{\textbf{12.00}} & \cellcolor{tong}\textcolor{blue}{\textbf{7.21}} & \cellcolor{tong}\textcolor{blue}{\textbf{11.18}} & \cellcolor{tong}\textcolor{pinkbold}{\textbf{12.90}} & \cellcolor{tong}\textcolor{blue}{\textbf{8.86}} & \cellcolor{tong}\textcolor{pinkbold}{\textbf{7.99}} \\
\end{tabular}
}
\end{table*}

\begin{table*}[htbp]
\centering
\setlength{\tabcolsep}{4.0pt}
\renewcommand{\arraystretch}{1.3} 
\captionsetup{aboveskip=5pt}
\caption{ Five-Fold Cross-Validation on the \textbf{BraTS2019} Dataset using \textit{Dice (\%)} Metric.}
\label{tab:supp_cv_dice}
\resizebox{\textwidth}{!}{
\begin{tabular}{l|lllllllllllllll}
Model &
  \multicolumn{3}{l}{\begin{tabular}[c]{@{}l@{}}\ \ \ \ \ \ \ \ \ \ \ \underline{Subset1}\\   \ \ WT      \ \ \ \ \ TC       \ \ \ \ \ ET\end{tabular}} &
  \multicolumn{3}{l}{\begin{tabular}[c]{@{}l@{}}\ \ \ \ \ \ \ \ \ \ \ \underline{Subset2}\\   \ \ WT      \ \ \ \ \ TC       \ \ \ \ \ ET\end{tabular}} &
  \multicolumn{3}{l}{\begin{tabular}[c]{@{}l@{}}\ \ \ \ \ \ \ \ \ \ \ \underline{Subset3}\\   \ \ WT      \ \ \ \ \ TC       \ \ \ \ \ ET\end{tabular}} &
  \multicolumn{3}{l}{\begin{tabular}[c]{@{}l@{}}\ \ \ \ \ \ \ \ \ \ \ \underline{Subset4}\\   \ \ WT      \ \ \ \ \ TC       \ \ \ \ \ ET\end{tabular}} &
  \multicolumn{3}{l}{\begin{tabular}[c]{@{}l@{}}\ \ \ \ \ \ \ \ \ \ \ \underline{Subset5}\\   \ \ WT      \ \ \ \ \ TC       \ \ \ \ \ ET\end{tabular}} \\ \cmidrule[0.5pt]{1-16}
3D U-Net         & 85.32 & 75.83 & 62.53 & 81.83 & 76.06 & 73.36 & 82.52 & 59.74 & 66.23 & 87.77 & 81.56 & 70.51 & 86.19 & 77.16 & 64.86 \\
nnUnet          & 86.54 & 79.21 & 75.44 & 87.10 & 81.26 & 77.21 & 87.22 & 80.77 & 77.00 & 87.49 & 78.33 & 76.88 & 88.81 & 79.00 & \textcolor{pinkbold}{\textbf{77.43}} \\
TransBTS        & 88.99 & 79.26 & \textcolor{pinkbold}{\textbf{76.91}} & 88.01 & 78.51 & 75.44 & 87.02 & 79.01 & 76.12 & 88.46 & 82.16 & \textcolor{pinkbold}{\textbf{78.43}} & 85.12 & 77.21 & 74.21 \\
SegResNet       & \textcolor{blue}{\textbf{90.02}} & \textcolor{pinkbold}{\textbf{84.39}} & 73.54 & 89.74 & 82.48 & 78.52 & 87.48 & 82.27 & 75.28 & 89.56 & 84.94 & 77.15 & 86.76 & 76.11 & 66.93 \\
SwinUNETR       & 89.27 & 80.29 & 72.26 & 88.98 & 82.04 & 78.11 & 87.11 & 81.23 & 76.67 & 89.02 & 81.98 & \textcolor{blue}{\textbf{77.88}} & 88.43 & 78.12 & 74.21 \\
SwinUNETRV2       & 89.44 & 80.76 & 72.33 & 89.09 & 81.82 & 78.88 & 88.01 & 81.73 & 77.27 & 88.92 & 83.05 & 77.14 & 88.49 & 78.82 & 74.51 \\
SegMamba        & 89.27 & 81.62 & 71.21 & 89.29 & 80.84 & 79.52 & 89.46 & 82.64 & \textcolor{blue}{\textbf{78.91}} & 88.70 & \textcolor{blue}{\textbf{86.23}} & 74.25 & 88.82 & 79.91 & 74.67 \\
DINO-Med3D        & 89.12 & 82.41 & \textcolor{blue}{\textbf{76.85}} & 88.75 & 82.03 & 76.20 & 88.04 & 81.16 & 74.72 & 88.47 & 81.52 & 75.64 & 88.92 & 82.23 & \textcolor{blue}{\textbf{76.59}} \\
\cmidrule[0.5pt]{1-16}
LightM-Unet      & 87.60 & 75.71 & 67.14 & 89.80 & 81.41 & 78.07 & 88.53 & 80.11 & 72.70 & 88.69 & 85.22 & 72.56 & 88.90 & 78.57 & 71.71 \\
SuperLightNet   & 88.09 & 79.51 & 70.30 & 89.38 & 82.30 & \textcolor{blue}{\textbf{81.12}} & 88.27 & 80.83 & 78.50 & 89.97 & 84.32 & 75.50 & 87.02 & 76.26 & 66.19 \\ 
M4Fuse-T         & 88.10 & 79.31 & 66.20 & 88.69 & 81.97 & 78.56 & 86.96 & 80.96 & 76.70 & 88.73 & 83.52 & 72.41 & 89.10 & 79.27 & 70.91 \\
M4Fuse-S         & 88.80 & 81.96 & 69.95 & 88.50 & 80.90 & 79.14 & 88.72 & 81.27 & 78.02 & 88.28 & 86.12 & 74.51 & 89.00 & 80.36 & 70.30 \\
M4Fuse-B         & 89.50 & 82.62 & 71.42 & 89.17 & 81.43 & 80.75 & 89.38 & 82.17 & \textcolor{pinkbold}{\textbf{79.11}} & 89.31 & \textcolor{pinkbold}{\textbf{86.62}} & 74.00 & 89.21 & 80.63 & 70.52 \\
M4Fuse-L         & 88.61 & 80.55 & 72.14 & \textcolor{blue}{\textbf{89.81}} & \textcolor{pinkbold}{\textbf{83.80}} & \textcolor{pinkbold}{\textbf{81.71}} & 88.79 & 80.78 & 76.89 & 89.09 & 83.94 & 74.57 & 88.16 & 79.65 & 72.24 \\
\cmidrule[0.5pt]{1-16}

\cellcolor{tong}MemoryPSI-T         \cellcolor{tong}& \cellcolor{tong}87.32 & \cellcolor{tong}79.45 & \cellcolor{tong}71.74 & \cellcolor{tong}87.65 & \cellcolor{tong}79.71 & \cellcolor{tong}72.08 & \cellcolor{tong}86.88 & \cellcolor{tong}79.94 & \cellcolor{tong}72.26 & \cellcolor{tong}88.54 & \cellcolor{tong}80.07 & \cellcolor{tong}72.39 & \cellcolor{tong}88.16 & \cellcolor{tong}79.93 & \cellcolor{tong}72.28  \\

\cellcolor{tong}MemoryPSI-S         \cellcolor{tong}& \cellcolor{tong}88.89 & \cellcolor{tong}81.42 & \cellcolor{tong}74.06 & \cellcolor{tong}88.54 & \cellcolor{tong}79.51 & \cellcolor{tong}75.21 & \cellcolor{tong}88.77 & \cellcolor{tong}\textcolor{blue}{\textbf{82.93}} & \cellcolor{tong}75.48 & \cellcolor{tong}88.49 & \cellcolor{tong}82.88 & \cellcolor{tong}75.64 & \cellcolor{tong}89.41 & \cellcolor{tong}80.86 & \cellcolor{tong}74.61  \\

\cellcolor{tong}MemoryPSI-B         \cellcolor{tong}& \cellcolor{tong}89.42 & \cellcolor{tong}82.38 & \cellcolor{tong}74.52 & \cellcolor{tong}89.71 & \cellcolor{tong}82.64 & \cellcolor{tong}74.77 & \cellcolor{tong}\textcolor{blue}{\textbf{89.96}} & \cellcolor{tong}82.89 & \cellcolor{tong}74.98 & \cellcolor{tong}\textcolor{blue}{\textbf{90.09}} & \cellcolor{tong}83.07 & \cellcolor{tong}75.19 & \cellcolor{tong}\textcolor{blue}{\textbf{90.17}} & \cellcolor{tong}\textcolor{blue}{\textbf{83.07}} & \cellcolor{tong}75.34  \\

\cellcolor{tong}MemoryPSI-L         \cellcolor{tong}& \cellcolor{tong}\textcolor{pinkbold}{\textbf{90.35}} & \cellcolor{tong}\textcolor{blue}{\textbf{83.41}} & \cellcolor{tong}75.68 & \cellcolor{tong}\textcolor{pinkbold}{\textbf{90.64}} & \cellcolor{tong}\textcolor{blue}{\textbf{83.62}} & \cellcolor{tong}75.93 & \cellcolor{tong}\textcolor{pinkbold}{\textbf{90.88}} & \cellcolor{tong}\textcolor{pinkbold}{\textbf{83.87}} & \cellcolor{tong}76.14 & \cellcolor{tong}\textcolor{pinkbold}{\textbf{91.04}} & \cellcolor{tong}84.05 & \cellcolor{tong}76.37 & \cellcolor{tong}\textcolor{pinkbold}{\textbf{91.14}} & \cellcolor{tong}\textcolor{pinkbold}{\textbf{84.25}} & \cellcolor{tong}76.48  \\
\end{tabular}
}
\end{table*}

\begin{table*}[htbp]
\centering
\setlength{\tabcolsep}{6.0pt}
\renewcommand{\arraystretch}{1.2} 
\captionsetup{aboveskip=5pt}
\caption{ Five-Fold Cross-Validation on the \textbf{BraTS2019} Dataset using \textit{HD95 (mm)} Metric.}
\label{tab:supp_cv_hd95}
\resizebox{\textwidth}{!}{
\begin{tabular}{l|lllllllllllllll}
Model &
  \multicolumn{3}{l}{\begin{tabular}[c]{@{}l@{}}\ \ \ \ \ \ \ \ \ \underline{Subset1}\\   WT      \ \ \ \ \ TC       \ \ \ \ \ \ ET\end{tabular}} &
  \multicolumn{3}{l}{\begin{tabular}[c]{@{}l@{}}\ \ \ \ \ \ \ \ \ \ \ \underline{Subset2}\\   WT      \ \ \ \ \ \ \ TC       \ \ \ \ \ \ ET\end{tabular}} &
  \multicolumn{3}{l}{\begin{tabular}[c]{@{}l@{}}\ \ \ \ \ \ \ \ \ \ \ \underline{Subset3}\\   WT      \ \ \ \ \ \ \ TC       \ \ \ \ \ \ \ \ ET\end{tabular}} &
  \multicolumn{3}{l}{\begin{tabular}[c]{@{}l@{}}\ \ \ \ \ \ \ \ \ \underline{Subset4}\\   WT      \ \ \ \ \ TC       \ \ \ \ \ \ ET\end{tabular}} &
  \multicolumn{3}{l}{\begin{tabular}[c]{@{}l@{}}\ \ \ \ \ \ \ \ \ \underline{Subset5}\\   WT      \ \ \ \ \ TC       \ \ \ \ \ \ \ \ ET\end{tabular}} \\ \cmidrule[0.5pt]{1-16}
3D U-Net         & 7.32 & 9.38 & 10.26 & 11.36 & 6.93 & 6.96 & 13.95 & 28.78 & 27.96 & 3.12 & 7.78 & 8.93 & 8.32 & 15.07 & 13.05 \\
nnUnet          & 5.87 & 4.76 & 6.44  & 4.99  & 3.80 & 4.33 & 5.07  & 5.12  & 4.74  & 4.32 & 6.27 & 5.83 & 4.10 & 5.89  & 5.11  \\
TransBTS        & 4.29 & 5.10 & \textcolor{blue}{\textbf{4.21}}  & 4.27  & 4.96 & 3.71 & 5.12  & 5.77  & 4.33  & 4.20 & 3.99 & 3.41 & 5.56 & 5.10  & 4.32  \\
SegResNet       & 4.45 & 6.46 & 6.85  & 3.33  & 3.61 & 2.43 & 4.49  & 3.99  & 4.37  & \textcolor{blue}{\textbf{2.60}} & 3.32 & 3.09 & 5.06 & 10.01 & 11.18 \\
SwinUNETR       & \textcolor{blue}{\textbf{1.89}} & 4.55 & 4.45  & 3.26  & 4.21 & 4.44 & 4.39  & 5.77  & 5.85  & 4.79 & 4.00 & 6.02 & 5.67 & 6.12  & 5.11  \\
SwinUNETRV2       & \textcolor{pinkbold}{\textbf{1.77}} & 4.30 & 4.39  & 3.57  & 4.08 & 4.15 & 4.43  & 5.00  & 5.48  & 4.66 & 4.27 & 5.72 & 5.41 & 5.99  & 5.23  \\
SegMamba        & 3.93 & 4.96 & 6.37  & 3.49  & 4.61 & 2.62 & 4.47  & 4.87  & \textcolor{blue}{\textbf{3.15}} & 4.50 & 4.05 & 6.10 & 4.99 & 9.75  & 10.61 \\
DINO-Med3D        & 3.72 & 4.70 & 4.81 & 3.84 & 4.85 & 4.94 & 4.15 & 5.28 & 5.46 & 3.91 & 4.97 & 5.13 & 3.78 & 4.80 & 4.91 \\
\cmidrule[0.5pt]{1-16}
LightM-Unet      & 6.12 & 5.27 & 6.71  & 4.00  & 5.53 & \textcolor{blue}{\textbf{2.17}} & 6.45  & 6.35  & 5.92  & 4.30 & 3.78 & 3.41 & \textcolor{pinkbold}{\textbf{2.54}} & 4.95  & 5.15  \\
SuperLightNet   & 7.12 & 8.95 & 9.55  & 4.03  & 3.67 & 3.05 & 4.14  & 5.37  & 3.84  & 2.68 & 3.11 & \textcolor{pinkbold}{\textbf{2.80}} & 5.73 & 10.68 & 7.42  \\ 
M4Fuse-T         & 2.70 & 4.71 & 5.41  & 3.59  & 4.46 & 2.86 & 4.98  & 6.45  & \textcolor{pinkbold}{\textbf{3.12}}  & 3.36 & 4.00 & 4.49 & 3.90 & 4.81  & 4.50  \\
M4Fuse-S         & 6.04 & 7.26 & 7.38  & 5.01  & 4.25 & 2.74 & 6.93  & 6.70  & 3.33  & 4.55 & \textcolor{blue}{\textbf{2.96}} & 3.59 & 5.41 & 5.52  & 4.93  \\
M4Fuse-B         & 4.24 & 5.12 & 5.45  & 4.37  & 4.75 & 2.56 & 4.56  & \textcolor{blue}{\textbf{3.66}}  & 3.29  & 4.39 & \textcolor{pinkbold}{\textbf{2.95}} & 4.81 & 3.16 & 6.73  & 7.65  \\
M4Fuse-L         & 2.51 & 5.26 & 5.50  & 3.21  & \textcolor{pinkbold}{\textbf{3.04}} & \textcolor{pinkbold}{\textbf{1.99}} & 4.38  & 4.94  & 4.30  & \textcolor{pinkbold}{\textbf{2.22}} & 3.06 & \textcolor{blue}{\textbf{3.01}} & 4.20 & 6.23  & 6.73 \\
\cmidrule[0.5pt]{1-16}

\cellcolor{tong}MemoryPSI-T         & \cellcolor{tong}3.94 & \cellcolor{tong}4.78 & \cellcolor{tong}5.24  & \cellcolor{tong}3.87  & \cellcolor{tong}4.69 & \cellcolor{tong}5.15 & \cellcolor{tong}3.79  & \cellcolor{tong}4.61  & \cellcolor{tong}5.06  & \cellcolor{tong}3.74 & \cellcolor{tong}4.58 & \cellcolor{tong}5.01 & \cellcolor{tong}3.76 & \cellcolor{tong}4.57  & \cellcolor{tong}5.04  \\
\cellcolor{tong}MemoryPSI-S         & \cellcolor{tong}3.63 & \cellcolor{tong}4.46 & \cellcolor{tong}4.97  & \cellcolor{tong}3.56  & \cellcolor{tong}4.38 & \cellcolor{tong}4.89 & \cellcolor{tong}3.88  & \cellcolor{tong}\textcolor{pinkbold}{\textbf{3.40}}  & \cellcolor{tong}4.61  & \cellcolor{tong}3.04 & \cellcolor{tong}4.26 & \cellcolor{tong}3.98 & \cellcolor{tong}3.44 & \cellcolor{tong}5.15  & \cellcolor{tong}5.75  \\
\cellcolor{tong}MemoryPSI-B         & \cellcolor{tong}3.14 & \cellcolor{tong}\textcolor{blue}{\textbf{3.86}} & \cellcolor{tong}4.24  & \cellcolor{tong}\textcolor{blue}{\textbf{3.06}}  & \cellcolor{tong}3.79 & \cellcolor{tong}4.18 & \cellcolor{tong}\textcolor{blue}{\textbf{2.98}}  & \cellcolor{tong}3.71  & \cellcolor{tong}4.09  & \cellcolor{tong}2.93 & \cellcolor{tong}3.27 & \cellcolor{tong}4.05 & \cellcolor{tong}2.94 & \cellcolor{tong}\textcolor{blue}{\textbf{4.07}}  & \cellcolor{tong}\textcolor{blue}{\textbf{4.04}}  \\
\cellcolor{tong}MemoryPSI-L         & \cellcolor{tong}2.83 & \cellcolor{tong}\textcolor{pinkbold}{\textbf{3.54}} & \cellcolor{tong}\textcolor{pinkbold}{\textbf{3.90}}  & \cellcolor{tong}\textcolor{pinkbold}{\textbf{2.76}}  & \cellcolor{tong}\textcolor{blue}{\textbf{3.46}} & \cellcolor{tong}3.82 & \cellcolor{tong}\textcolor{pinkbold}{\textbf{2.70}}  & \cellcolor{tong}\textcolor{pinkbold}{\textbf{3.40}}  & \cellcolor{tong}3.76  & \cellcolor{tong}2.65 & \cellcolor{tong}3.35 & \cellcolor{tong}3.72 & \cellcolor{tong}\textcolor{blue}{\textbf{2.66}} & \cellcolor{tong}\textcolor{pinkbold}{\textbf{3.35}}  & \cellcolor{tong}\textcolor{pinkbold}{\textbf{3.70}}  \\
\end{tabular}
}
\end{table*}

\clearpage
\clearpage

\end{document}